\documentclass[10pt,twocolumn,letterpaper]{article}
\usepackage[T1]{fontenc}
\usepackage{times}
\usepackage[margin=0.8in,columnsep=0.28in]{geometry}
\usepackage{amsmath,amssymb,graphicx,booktabs,multirow,tabularx}
\usepackage{float,algorithm,algpseudocode}
\usepackage[font=small,labelfont=bf]{caption}
\usepackage[numbers,sort&compress]{natbib}
\usepackage[hyphens]{url}
\usepackage{xcolor}
\definecolor{linkblue}{HTML}{285476}
\usepackage[colorlinks,allcolors=linkblue]{hyperref}
\newcommand{\aspatitle}{Control Trajectory Learning for World Action Models via Hierarchical Action-Structured Predictive Alignment}
\title{\bfseries\aspatitle}
\author{%
  Yuxuan Yan\textsuperscript{1,2},\enspace
  Na Lu\textsuperscript{1},\enspace
  Zexing Wu\textsuperscript{1,2},\enspace
  Zhuohao Li\textsuperscript{2,3},\enspace
  Ruofan Yan\textsuperscript{1,4},\enspace
  Zhilin Zhao\textsuperscript{2,3}\\[4pt]
  {\small
    \textsuperscript{1}Xi'an Jiaotong University\quad
    \textsuperscript{2}Shenzhen Loop Area Institute\quad
    \textsuperscript{3}Sun Yat-sen University\quad
    \textsuperscript{4}Hong Kong Polytechnic University}}
\date{}
\hypersetup{pdfauthor={Yuxuan Yan, Na Lu, Zexing Wu, Zhuohao Li, Ruofan Yan, Zhilin Zhao}}

\hypersetup{pdftitle={\aspatitle}}

\begin{document}
\maketitle
\begin{abstract}
A common design in world action models feeds action chunks into a video generation model for joint denoising, with each action token encoding all control channels at a single timestep. However, this layout mixes control channels within token vectors and spreads their waveforms across the time sequence, leaving channel-specific motion patterns and cross-channel dependencies implicit in mixed timestep representations.
We introduce AsPa, a world action model that learns a trajectory-level policy through hierarchical \textbf{A}ction-\textbf{s}tructured \textbf{P}redictive \textbf{a}lignment. AsPa structures the action chunk by control channel, encoding each channel’s waveform over the full prediction horizon as a single action token.  
We extend this trajectory structure across multiple levels of temporal detail and use auxiliary inverse dynamics models to provide hierarchical supervision for visual learning. The auxiliary networks predict discrete cosine transform coefficients of structured action trajectories from intermediate video features at multiple layers. 
Increasing the coefficient budget with network depth provides nested supervision targets, from broad motion trends to finer temporal variations.
By combining trajectory-level context within action tokens with coarse-to-fine supervision, AsPa introduces an inductive bias for learning coordinated motion across channels and capturing control-relevant visual dynamics.
Experiments show that AsPa achieves an average success rate of 94.17\% on RoboTwin and improves manipulation performance on real-world tasks.
\end{abstract}

\section{Introduction}
\label{sec:introduction}
\begin{figure}[t]
    \centering
    \includegraphics[width=0.8\linewidth]{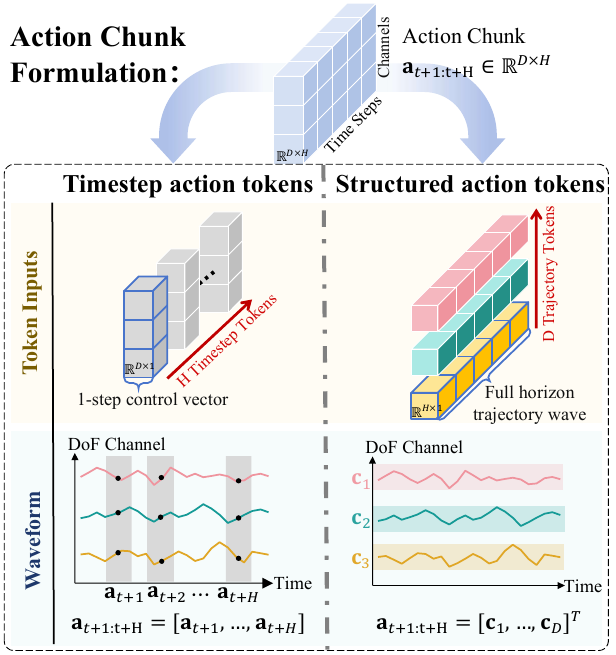}
    \caption{\textbf{Action token organization.} Timestep tokens group control variables in a single vector, spreading each channel’s trajectory across the token sequence. AsPa encodes each channel’s full-horizon waveform as a single token, providing richer temporal context within action tokens for learning correspondences between actions and visual dynamics.
    }
    \label{fig:action_tokenization}
\end{figure}
Generalist robot manipulation policies~\cite{chi2025diffusion,firoozi2025foundation,zhang2026harness} learn to control robots by mapping multimodal inputs to actions. Vision–language–action (VLA) models, for example, generate robot actions conditioned on visual observations and language instructions~\cite{kim2024openvla,black2024pi_0,haon2025mechanistic}. Pretrained video generation models such as WAN~\cite{wan2025wan} and Cosmos~3~\cite{nvidia2026cosmos3} capture spatiotemporal regularities in object motion and interaction. These priors are relevant to robot control, where anticipating how an action may change the scene can inform action selection. World action models (WAMs) bring this predictive perspective into policy learning by coupling future visual prediction with robot action generation~\cite{wang2026eva,yuan2026fast,ye2026world}.

On the policy side, the action stream of a WAM incorporates action chunking~\cite{zhao2023learning} into flow matching. A common timestep-based tokenization encodes the full control vector at each future timestep as a single token and uses bidirectional attention to model dependencies within the chunk.
As illustrated in Figure~\ref{fig:action_tokenization}, timestep-based tokenization encodes the control vector at each time step as a unit of action, distributing trajectories across the sequence. For example, gripper commands occupy one coordinate in each action vector, so an opening or closing trajectory spans multiple timestep tokens. Consequently, each token’s input embedding represents an instantaneous control vector without explicitly capturing an individual channel’s temporal evolution.
The limited temporal context of each timestep token may hinder action series forecasting in WAMs~\cite{nie2022time}.  This raises a representation question: can organizing attention around complete channel trajectories provide a useful inductive bias for policy learning?

On the visual side, WAMs predict future observations through video generation objectives that supervise both motion and appearance details, such as textures and backgrounds~\cite{lipman2022flow,rombach2022high}. These objectives shape intermediate video features indirectly, without explicitly specifying how they should represent information relevant to action prediction. In visual generation, REPA~\cite{yu2025repa} demonstrates the benefits of supervising intermediate diffusion representations through alignment with pretrained visual features. For WAMs, a key challenge is therefore to guide intermediate video features toward motion information that supports action prediction, from broad motion trends to fine temporal variations.

In this paper, we propose AsPa, a world action model that learns visuomotor policy through Hierarchical Action-Structured Predictive Alignment. AsPa uses each control channel’s full-horizon trajectory as the basic unit for connecting action prediction with visual dynamics. As illustrated in Figure~\ref{fig:action_tokenization}, we reorganize each action chunk by control channel and encode each channel’s complete temporal waveform as a single token. Each token therefore captures the temporal evolution of one control variable, allowing attention to compare motion patterns across channels. This organization introduces a temporal inductive bias into flow-based policy learning, encouraging the model to learn coordinated motion and associate it with visual dynamics. 
Furthermore, we use these structured control trajectories to supervise video features at multiple depths.
We extract intermediate future video features at multiple depths and use inverse dynamics models (IDMs) to predict the discrete cosine transform (DCT) coefficients of action trajectories. By retaining progressively more coefficients at deeper layers, the auxiliary targets extend from low-frequency motion structure to finer temporal details. DCT truncation is used only to construct these auxiliary targets and the action stream remains supervised on the original action trajectories. The resulting hierarchical prediction task provides direct action-related supervision for video representation learning, complementing the joint WAM objective.
Experiments on simulation benchmarks and real-world tasks demonstrate the effectiveness of AsPa. On LIBERO and RoboTwin, it achieves average success rates of 98.8\% and 94.17\%, respectively. Our analysis shows that action structuring increases the mutual information between action queries and visual keys in different frameworks. 
Overall, our contributions can be summarized as follows:

\begin{itemize}
    \item We adapt trajectory action structuring to action flow matching, encoding each control channel’s waveform as a single token to expose temporal patterns and cross-channel dependencies.
    \item We propose hierarchical predictive alignment that supervises intermediate video features, guiding the learning of action-relevant visual representations.
    \item Extensive experiments demonstrate the effectiveness of AsPa across simulation and real-world tasks.
\end{itemize}

\section{Related Work}
\label{sec:related_work}
\subsection{Video World Modeling}
\label{sec:video_world_modeling}
World models support robot control by connecting future visual prediction with action generation. Sampling-based planning methods evaluate candidate action sequences using predicted future outcomes~\cite{assran2025v,kim2026cosmos}. Another approach generates visual plans and converts them into executable actions using an inverse dynamics model~\cite{du2023learning,chi2025wow}. This design draws on video generation priors but requires visual generation followed by action decoding at inference. Joint prediction methods model future video and actions within a shared architecture~\cite{ye2026world}. Fast-WAM~\cite{yuan2026fast} further shows that joint training with video prediction can benefit policy learning, highlighting the value of visual supervision during training.
However, joint supervision at the output level does not explicitly use action information at multiple frequency scales to guide alignment between the modalities.

\subsection{Time Series Action Modeling}
\label{sec:time_series_action_modeling}
Action chunking predicts future command sequences~\cite{zhao2023learning}, while tokenization organizes their timestep and control dimensions. Early methods discretize individual control values at each timestep~\cite{kim2024openvla}. FAST~\cite{pertsch2025fast} compresses action trajectories by applying DCT along the time axis, followed by coefficient quantization and byte-pair encoding. FreqPolicy~\cite{zhong2025freqpolicy} further models hierarchical DCT frequency components autoregressively with continuous latent tokens.
For flow-based policies~\cite{black2024pi_0,ni2026semanticvla,bi2026motus}, timestep token organization remains a mainstream design choice.
These tokens mix control variables and distribute channel trajectories across the sequence.
An alternative comes from time series forecasting~\cite{nie2022time}, where variable tokenization~\cite{liu2023itransformer} captures each channel’s temporal evolution within a token and uses attention to model cross-channel dependencies.

\section{Preliminaries}
\label{sec:preliminaries}
\begin{figure*}[t]
    \centering
    \includegraphics[width=\textwidth]{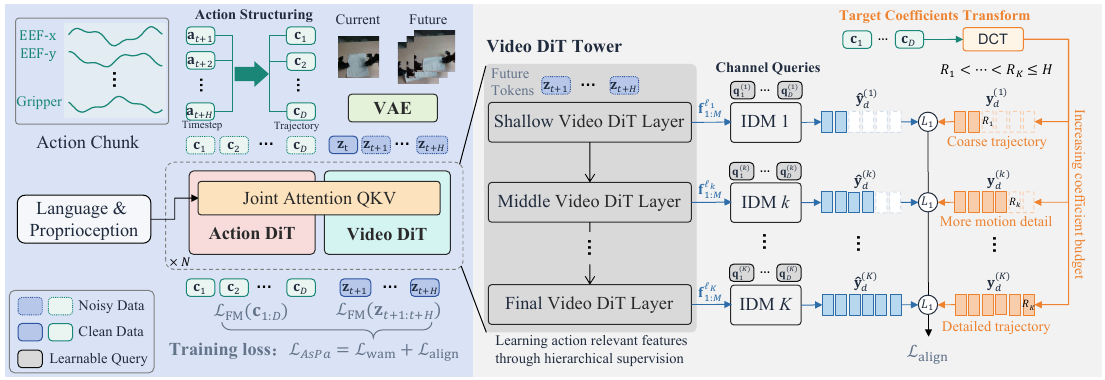}
    \caption{\textbf{Overview of AsPa.} AsPa organizes action tokens over full-horizon control channel trajectories. Training-only IDMs directly predict trajectory DCT coefficients from video features at multiple depths, with one query per control channel. Each query outputs $R_k$ DCT coefficients at depth $\ell_k$. Increasing the coefficient budget at deeper layers provides coarse-to-fine action supervision.}
    \label{fig:aspa_overview}
\end{figure*}

\subsection{Problem Formulation}
\label{sec:problem_formulation}
At control step $t$, we have a composite visual observation $\mathbf{v}_t$, a proprioceptive state $\mathbf{s}_t$, and a task instruction $\mathcal{I}$. The visuomotor policy predicts an action chunk:
\begin{equation}
    \mathbf{a}_{t+1:t+H}=[\mathbf{a}_{t+1},\ldots,\mathbf{a}_{t+H}]
    \in\mathbb{R}^{D\times H},
    \label{eq:action_chunk}
\end{equation}
where $\mathbf{a}_{t+h}\in\mathbb{R}^{D}$ is the action vector at step $t+h$ for $h=1,\ldots,H$, $H$ is the prediction horizon, and $D$ is the number of control channels. Each action vector $\mathbf{a}_{t+h}$ is embedded as a single action token, which combines robot channels at each timestep while distributing each channel's trajectory across multiple tokens. Let $\mathbf{v}_{t+1:t+H}$ denote the corresponding future video clip. A world action model learns the conditional joint distribution:
\begin{equation}
    \begin{aligned}
        & p_\theta\bigl(\mathbf{a}_{t+1:t+H},
        \mathbf{v}_{t+1:t+H}\mid
        \mathbf{v}_{t},\mathbf{s}_{t},\mathcal{I}\bigr).
    \end{aligned}
    \label{eq:joint_video_action_distribution}
\end{equation}
This joint formulation allows the model to learn dependencies between control trajectories and visual dynamics.

\subsection{World Action Model}
\label{sec:world_action_model}
Let $\mathcal{C}_t=(\mathbf{v}_t,\mathbf{s}_t,\mathcal{I})$ denote the conditioning context. In WAMs built on pretrained video generators~\cite{wan2025wan}, a variational autoencoder (VAE) encodes $[\mathbf{v}_t,\mathbf{v}_{t+1:t+H}]$, yielding future video latents $\mathbf{z}_{t+1:t+H}$ and an observed frame latent $\mathbf{z}_t$. 
A Diffusion Transformer (DiT) $f_{\theta}$ with $N$ layers jointly predicts
velocity fields for actions and video latents. For either modality, the interpolation path of flow matching is defined as:
\begin{equation}
    \mathbf{x}_{\tau}=(1-\tau)\mathbf{x}+\tau\boldsymbol{\epsilon},
    \label{eq:flow_matching_path}
\end{equation}
where $\mathbf{x}$ denotes clean data, $\tau\in[0,1]$ is the noise level, and
$\boldsymbol{\epsilon}$ is standard Gaussian noise with matching
dimensions. We use $\tau_a$ and $\tau_v$ to denote the noise
levels for actions and video latents, respectively. The flow matching objective for $\mathbf{x}$ is:
\begin{equation}
    \begin{aligned}
        &\mathcal{L}_{\mathrm{FM}}(\mathbf{x},\boldsymbol{\epsilon},\tau)
        =\mathbb{E}_{\mathbf{x},\boldsymbol{\epsilon},\tau}\|f_{\theta}(\mathbf{x}_{\tau},\tau;\mathcal{C}_t)
        -(\boldsymbol{\epsilon}-\mathbf{x})\|^2,
    \end{aligned}
    \label{eq:generic_flow_matching_objective}
\end{equation}
where $\hat{\mathbf{u}}_\tau=f_\theta(\cdot)$ is the predicted velocity field. 
Applying this objective to both modalities gives:
\begin{equation}
    \begin{aligned}
        &\mathcal{L}_{\mathrm{wam}}
        =\mathcal{L}_{\mathrm{video}}+\mathcal{L}_{\mathrm{action}} \\
        &=\mathcal{L}_{\mathrm{FM}}(\mathbf{z}_{t+1:t+H},\boldsymbol{\epsilon}_v,\tau_v)+\mathcal{L}_{\mathrm{FM}}(\mathbf{a}_{t+1:t+H},\boldsymbol{\epsilon}_a,\tau_a).
    \end{aligned}
    \label{eq:base_flow_objective}
\end{equation}
These flow matching objectives supervise video and action generation but do not explicitly require intermediate video features to encode information predictive of control trajectories. This motivates a hierarchical pyramid of trajectory supervision that guides intermediate visual features to learn action dynamics at different levels of temporal detail.

\section{Method}
\label{sec:method}
The overall framework of AsPa is shown in Figure~\ref{fig:aspa_overview}. AsPa combines trajectory-structured action tokens with hierarchical predictive alignment. Action structuring exposes temporal patterns within each trajectory channel, while alignment guides video features to capture action-relevant dynamics.

\subsection{Trajectory-Structured Action Tokens}
\label{sec:action_structuring}
We revisit timestep-based tokenization for time series, where adjacent time points share little semantic structure.
We adapt the variable-centric formulation of iTransformer~\cite{liu2023itransformer} to flow-based action denoising by encoding each control channel’s full-horizon trajectory as a noisy token.
Each token preserves the temporal order of motion over the prediction horizon, providing a temporal inductive bias that helps attention identify dependencies across control channels. Given the action chunk $\mathbf{a}_{t+1:t+H}=\bigl[\mathbf{a}_{t+1},\ldots,\mathbf{a}_{t+H}\bigr]$, we define the full-horizon trajectory of control channel $d\in\{1,\ldots,D\}$ as:
\begin{equation}
    \mathbf{c}_{d}
    =\bigl[a_{t+1,d},\ldots,a_{t+H,d}\bigr]^\top
    \in\mathbb{R}^{H},
    \label{eq:channel_trajectory}
\end{equation}
where $a_{t+1,d}$ denotes the component of $\mathbf{a}_{t+1}$ corresponding to channel $d$. Control channel $d$ corresponds to an actuated quantity, such as a joint angle, an end-effector coordinate, or a gripper command. Stacking channel trajectories as columns gives $\mathbf{c}_{1:D}=[\mathbf{c}_1,\ldots,\mathbf{c}_D]\in\mathbb{R}^{H\times D}$. Thus, $\mathbf{a}_{t+1:t+H}=\mathbf{c}_{1:D}^{\top}$, whose rows are control channel trajectories. The transposition preserves all control values and the temporal order within each channel waveform.
Applying the flow matching objective in Eq.~\eqref{eq:generic_flow_matching_objective} to the temporal structure of control trajectories gives the action loss:
\begin{equation}
    \mathcal{L}_{\mathrm{action}}
    =\mathcal{L}_{\mathrm{FM}}(\mathbf{c}_{1:D},\boldsymbol{\epsilon}_a,\tau_a).
    \label{eq:structured_action_objective}
\end{equation}
Each action token can attend to other visible action tokens and video tokens, allowing the model to relate control channel trajectories to visual information. This reorganization introduces an inductive bias toward modeling the temporal waveform of each control channel.
Moreover, action structuring reduces the action token count from $H$ to $D$ (typically $H > D$), which is particularly useful for long-horizon control. We further investigate its effects on visual attention and control performance across both VLA and WAM policies in Section~\ref{sec:action_structuring_generality}.

\subsection{Hierarchical Predictive Alignment}
\label{sec:hierarchical_video_action_alignment}
We introduce hierarchical predictive supervision at multiple DiT depths to connect intermediate video representations with structured action trajectories. As shown on the right-hand side of Figure~\ref{fig:aspa_overview}, each selected layer is equipped with an auxiliary inverse dynamics model (IDM) implemented with a Q-Former architecture~\cite{li2023blip}. We transform trajectories into the DCT domain and vary the truncation level across depths to construct coarse-to-fine alignment targets.

Let $K$ denote the number of auxiliary IDMs and $\ell_1<\cdots<\ell_K$ their associated depths. Let $\mathbf{f}_{1:M}^{(\ell_k)}$ denote the future-video token representations at depth $\ell_k$, where $M$ is the number of tokens corresponding to the video over the $H$-step prediction horizon. We assign a set of learned queries corresponding to $D$ control channels, giving $\mathbf{q}_{1:D}^{(k)}=[\mathbf{q}_1^{(k)},\ldots,\mathbf{q}_D^{(k)}]$. The IDM uses self-attention among these queries and cross-attention to $\mathbf{f}_{1:M}^{(\ell_k)}$. An output projection maps each query to $R_k$ DCT coefficients, giving the direct prediction:
\begin{equation}
    \hat{\mathbf{y}}_{1:D}^{(k)}
    =
    \operatorname{IDM}_k
    \bigl(\mathbf{q}_{1:D}^{(k)}, \mathbf{f}_{1:M}^{(\ell_k)}\bigr),
    \label{eq:hierarchical_idm_prediction}
\end{equation}
where $\hat{\mathbf{y}}_{1:D}^{(k)}\in\mathbb{R}^{R_k\times D}$ contains one coefficient vector per control channel, with $1\leq R_1\leq\cdots\leq R_K\leq H$. The per-query output dimension $R_k$ increases with depth. The IDMs provide auxiliary supervision by predicting these action coefficients from future video representations. These training-only modules are removed at inference.

For each IDM output, the corresponding target $\mathbf{y}_d^{(k)}\in\mathbb{R}^{R_k}$ contains the first $R_k$ DCT coefficients~\cite{pertsch2025fast} of the recorded trajectory for channel $d$, with entries:
\begin{equation}
    \begin{aligned}
        y_{d,r}^{(k)}
        & =\beta_r\sum_{h=1}^{H}a_{t+h,d}
        \cos\!\left[\frac{\pi r}{H}\left(h-\frac{1}{2}\right)\right], \\
        & \qquad r=0,\ldots,R_k-1,
    \end{aligned}
    \label{eq:truncated_dct_targets}
\end{equation}
where $\beta_0=1/\sqrt{H}$ and $\beta_r=\sqrt{2/H}$ for $r>0$ ensure orthonormality. Each learned query predicts one channel’s retained DCT coefficients from visual features, preserving the channel-wise organization in the frequency domain.
We sum the per-IDM mean absolute errors to obtain the alignment loss:
\begin{equation}
        \mathcal{L}_{\mathrm{align}}
         =\sum_{k=1}^{K}\frac{1}{DR_k}\sum_{d=1}^{D}
        \left\|\hat{\mathbf{y}}_{d}^{(k)}
        -\mathbf{y}_{d}^{(k)}\right\|_1.
    \label{eq:hierarchical_predictive_alignment_loss}
\end{equation}
We use an L1 loss to maintain sensitivity to small prediction errors in high-frequency coefficients.
Gradients through the IDMs update the video features and preceding DiT layers to learn action patterns at multiple frequency scales.

The coefficient budgets define nested targets over the full prediction horizon. We increase $R_k$ with network depth, progressively expanding the supervised frequency range. Shallow IDMs predict low-frequency components that describe the overall trajectory shape, while deeper IDMs additionally capture higher-frequency components associated with finer and more rapid motion variations~\cite{strang1999discrete}. This design imposes an explicit prior on the action information learned at different depths, rather than applying the same target throughout the network. Matching these targets through Eq.~\eqref{eq:hierarchical_predictive_alignment_loss} provides direct action-related supervision to intermediate video features, encouraging them to capture hierarchical motion dynamics.

\subsection{Training Objectives}
\label{sec:training_objectives}
We replace the action term in the joint flow matching objective in Eq.~\eqref{eq:base_flow_objective} with the structured action loss in Eq.~\eqref{eq:structured_action_objective}, and then combine the resulting objective with the predictive alignment loss in Eq.~\eqref{eq:hierarchical_predictive_alignment_loss}. The total objective is:
\begin{equation}
    \mathcal{L}_{\mathrm{AsPa}}
    =\mathcal{L}_{\mathrm{wam}}+\mathcal{L}_{\mathrm{align}}.
    \label{eq:total_training_objective}
\end{equation}
Algorithm~\ref{alg:aspa_training} summarizes the training procedure of AsPa, including action structuring, joint flow matching, and hierarchical action supervision.
\begin{table*}[!t]
	\centering
	\caption{\textbf{Closed-loop success rates (\%) on RoboTwin and LIBERO.}
		\textit{P.T.} indicates prior training on robot data before target task training.}
	\label{tab:main_results}
	\footnotesize
	\setlength{\tabcolsep}{4pt}
	\renewcommand{\arraystretch}{1.12}
	\begin{tabular*}{0.85\textwidth}{@{}lc|@{\extracolsep{\fill}}cccccccc@{\hspace{5pt}}}
		\toprule
		\multirow{2}{*}{Method} & \multirow{2}{*}{\textit{P.T.}} & \multicolumn{3}{c}{RoboTwin} & \multicolumn{5}{c}{LIBERO} \\
		\cmidrule(lr){3-5} \cmidrule(l){6-10}
		& & Clean & Rand. & Avg. & Spatial & Object & Goal & Long & Avg. \\
		\midrule
		\multicolumn{10}{l}{\textit{VLA policies}} \\
		Diffusion Policy~\cite{chi2025diffusion} & $\times$ & 28.04 & 0.64 & 14.34 & 78.3 & 92.5 & 68.3 & 50.5 & 72.4 \\
		OpenVLA-OFT~\cite{kim2025fine} & $\checkmark$ & -- & -- & -- & 97.6 & 98.4 & 97.9 & 94.5 & 97.1 \\
		$\pi_{0.5}$~\cite{intelligence2025pi_} & $\checkmark$ & 82.74 & 76.76 & 79.75 & 98.8 & 98.2 & 98.0 & 92.4 & 96.9 \\
		X-VLA~\cite{zheng2026xvla} & $\checkmark$ & 72.80 & 72.84 & 72.82 & 98.2 & 98.6 & 97.8 & 97.6 & 98.1 \\
		ABot-M0~\cite{yang2026abot} & $\checkmark$ & 86.06 & 85.08 & 85.57 & 98.8 & 99.8 & 99.0 & 96.6 & 98.6 \\
		StarVLA-$\alpha$~\cite{ye2026starvlaalpha} & $\times$ & 88.20 & 88.30 & 88.25 & 99.0 & 99.8 & 98.5 & 94.1 & 97.9 \\
		
		\midrule
		\multicolumn{10}{l}{\textit{WAM policies}} \\
		Motus~\cite{bi2026motus} & $\checkmark$ & 88.66 & 87.02 & 87.84 & 96.8 & 99.8 & 96.6 & 97.6 & 97.7 \\
		Cosmos Policy~\cite{kim2026cosmos} & $\times$ & -- & -- & -- & 98.1 & \textbf{100.0} & 98.2 & 97.6 & 98.5 \\
		LingBot-VA~\cite{lingbot-va2026} & $\checkmark$ & 92.93 & 91.55 & 92.24 & 98.5 & 99.6 & 97.2 & \textbf{98.5} & 98.5 \\
		Fast-WAM~\cite{yuan2026fast} & $\times$ & 91.88 & 91.78 & 91.83 & 98.2 & \textbf{100.0} & 97.0 & 95.2 & 97.6 \\
		LingBot-VA 2.0~\cite{zhang2026lingbotva2} & $\checkmark$ & 93.80 & 93.40 & 93.60 & -- & -- & -- & -- & -- \\
		4D-WAM~\cite{yang2026fourdwam} & $\times$ & 91.92 & 90.76 & 91.34 & 98.8 & 99.5 & 98.6 & 97.4 & 98.6 \\
		Streaming-WAM~\cite{huang2026streamingwam} & $\times$ & 91.68 & 91.80 & 91.74 & 98.8 & \textbf{100.0} & 97.8 & 96.8 & 98.4 \\
		1Step-WAM~\cite{su20261step} & $\times$ & 91.10 & 90.68 & 90.89 & 97.4 & 99.2 & 95.4 & 94.2 & 96.6 \\
		\midrule
		\textbf{AsPa (ours)} & $\times$ & \textbf{94.36} & \textbf{93.98} & \textbf{94.17} & \textbf{99.2} & 99.2 & \textbf{99.2} & 97.6 & \textbf{98.8} \\
		\bottomrule
	\end{tabular*}
	\par\smallskip
\end{table*}

\begin{algorithm}[H]
    \caption{AsPa Training Step}
    \label{alg:aspa_training}
    \footnotesize
    \begin{algorithmic}[1]
        \Require context $\mathcal{C}_t$, future video $\mathbf{v}_{t+1:t+H}$, actions $\mathbf{a}_{t+1:t+H}$
        \State Encode $[\mathbf{v}_t,\mathbf{v}_{t+1:t+H}]$ with the VAE; retain future latents $\mathbf{z}_{t+1:t+H}$
        \State Sample Gaussian noise $\boldsymbol{\epsilon}_a,\boldsymbol{\epsilon}_v$ and noise levels $\tau_a,\tau_v\in[0,1]$
        \State $\mathbf{c}_d\gets[a_{t+1,d},\ldots,a_{t+H,d}]^\top$, $d=1,\ldots,D$ \Comment{Eq.~\eqref{eq:channel_trajectory}}
        \State $\mathcal{L}_{\mathrm{wam}}\gets\mathcal{L}_{\mathrm{FM}}(\mathbf{z}_{t+1:t+H},\boldsymbol{\epsilon}_v,\tau_v)$
        \Statex \hspace{\algorithmicindent}$\phantom{\mathcal{L}_{\mathrm{wam}}\gets}{}+\mathcal{L}_{\mathrm{FM}}(\mathbf{c}_{1:D},\boldsymbol{\epsilon}_a,\tau_a)$ \Comment{Eqs.~\eqref{eq:base_flow_objective},~\eqref{eq:structured_action_objective}}

        \State $\mathcal{L}_{\mathrm{align}}\gets0$
        \For{$k=1,\ldots,K$}
        \Comment{Coarse-to-fine: $R_1\leq\cdots\leq R_K\leq H$}
        \State $\hat{\mathbf{y}}_{1:D}^{(k)}\gets\operatorname{IDM}_k(\mathbf{q}_{1:D}^{(k)},\mathbf{f}_{1:M}^{(\ell_k)})$ \Comment{Eq.~\eqref{eq:hierarchical_idm_prediction}}
        \For{$d=1,\ldots,D$}
            \State$\mathbf{y}_d\gets\operatorname{DCT}(\mathbf{c}_d)$
            \State $\mathbf{y}_d^{(k)}\gets[y_{d,0},\ldots,y_{d,R_k-1}]^\top$ \Comment{Eq.~\eqref{eq:truncated_dct_targets}}
        \EndFor
        \State $\mathcal{L}_{\mathrm{align}}\gets\mathcal{L}_{\mathrm{align}}+\frac{1}{DR_k}\sum_{d=1}^{D}\|\hat{\mathbf{y}}^{(k)}_d-\mathbf{y}_d^{(k)}\|_1$
        \EndFor
        \State $\mathcal{L}_{\mathrm{AsPa}}\gets\mathcal{L}_{\mathrm{wam}}+\mathcal{L}_{\mathrm{align}}$ \Comment{Eq.~\eqref{eq:total_training_objective}}
        \State Update the whole model with $\nabla\mathcal{L}_{\mathrm{AsPa}}$
    \end{algorithmic}
\end{algorithm}


\section{Experiments}
\label{sec:experiments}

\subsection{Experimental Setup}
\label{sec:experimental_setup}
AsPa combines the Wan2.2 TI2V 5B video backbone~\cite{wan2025wan,wan2025wan22} with a randomly initialized 1B action expert in a mixture-of-transformers (MoT) architecture~\cite{liang2025mixtureoftransformers}. We attach auxiliary IDMs at layers 8, 16, and 24 of the video stream and at its output layer with coefficient budgets of 8, 12, 16, and 24, respectively. Each IDM uses two Transformer blocks with a hidden dimension of 1,024 and contains approximately 40M parameters. These auxiliary modules are used only during training and are removed at inference.
The robot clips contain the current frame and 32 future frames, covering the 32-step action horizon. We train AsPa on 8 NVIDIA H100 GPUs with a global batch size of 256. We optimize all parameters with a peak learning rate of $10^{-4}$ and a weight decay of $10^{-2}$.

We evaluate AsPa on LIBERO~\cite{liu2023libero}, LIBERO-Plus~\cite{fei2026liberoplus}, RoboTwin 2.0~\cite{chen2025robotwin}, RoboCasa~\cite{robocasa2024}, and real-world tasks to assess its closed-loop control performance. LIBERO-Plus tests robustness to perturbations of the original LIBERO environments. On RoboTwin 2.0, we use all 50 tasks and the full training datasets under both the Clean and Randomized protocols. On RoboCasa, we evaluate all methods on a subset of kitchen manipulation tasks~\cite{kim2026cosmos}. Detailed training and inference settings for each benchmark are provided in the supplementary material.

\subsection{Main Results}
\label{sec:main_results}
Table~\ref{tab:main_results} compares the success rates on LIBERO~\cite{liu2023libero} and RoboTwin~\cite{chen2025robotwin}, two widely used benchmarks for robotic manipulation. LIBERO comprises spatial, object, goal, and long-horizon task suites, while RoboTwin covers 50 bimanual tasks under Clean and Randomized conditions. We include reported results from VLA policies, including OpenVLA-OFT~\cite{kim2025fine}, $\pi_{0.5}$~\cite{intelligence2025pi_}, and StarVLA-$\alpha$~\cite{ye2026starvlaalpha}, alongside WAMs such as Cosmos Policy~\cite{kim2026cosmos},  LingBot-VA~\cite{lingbot-va2026}, and Fast-WAM~\cite{yuan2026fast}.
AsPa achieves the highest average success rates among the compared methods on both benchmarks, reaching 98.8\% on LIBERO and 94.17\% on RoboTwin. On RoboTwin, AsPa achieves performance comparable to the strong LingBot-VA 2.0~\cite{zhang2026lingbotva2} baseline, with a 0.57 percentage-point advantage. These results demonstrate strong performance across single-arm and bimanual tasks under varied temporal and environmental demands. Notably, AsPa achieves these results without additional robot data pretraining.

Table~\ref{tab:libero_plus_robocasa} reports performance on LIBERO-Plus~\cite{fei2026liberoplus} and kitchen manipulation tasks on RoboCasa~\cite{robocasa2024}. AsPa achieves the highest LIBERO-Plus success rate among the compared methods, reaching 73.2\% and exceeding OpenWAM-$\alpha$~\cite{wang2026openwam} by 4.0 percentage points. On RoboCasa, AsPa achieves 63.6\% with only 1,200 training demonstrations, ranking second to Cosmos Policy~\cite{kim2026cosmos}.  Fast-WAM~\cite{yuan2026fast} has a similar architecture to AsPa but achieves only 51.5\% on LIBERO-Plus and 44.1\% on RoboCasa, trailing AsPa by 21.7 and 19.5 percentage points, respectively. 
Together, these results suggest that AsPa performs robustly under visual perturbations across diverse manipulation tasks, consistent with our goal of learning action-relevant visual representations.

\begin{table}[t]
    \centering
    \caption{\textbf{More results on additional simulation benchmarks.}
        We report average results on LIBERO-Plus and RoboCasa.}
    \label{tab:libero_plus_robocasa}
    \footnotesize
    \setlength{\tabcolsep}{3pt}
    \renewcommand{\arraystretch}{1.1}
    \begin{tabular*}{0.9\columnwidth}{@{}lc|@{\extracolsep{\fill}}cc@{\hspace{12pt}}}
        \toprule
        Method & \textit{P.T.} & LIBERO-Plus & RoboCasa \\
        \midrule
        Cosmos Policy~\cite{kim2026cosmos} & $\times$ & 68.4 & \textbf{67.1} \\
        DreamZero~\cite{ye2026world} & $\times$ & 66.3 & 62.4 \\
        Fast-WAM~\cite{yuan2026fast} & $\times$ & 51.5 & 44.1 \\
        OpenWAM-$\alpha$~\cite{wang2026openwam} & $\checkmark$ & 69.2 & 54.1 \\
        \midrule
        \textbf{AsPa (ours)} & $\times$ & \textbf{73.2} & 63.6 \\
        \bottomrule
    \end{tabular*}
\end{table}

\subsection{Ablation Study}
\label{sec:ablation_study}

\subsubsection{Component Analysis}
\label{sec:component_ablation}
Table~\ref{tab:component_ablation} evaluates action structuring (AS) and hierarchical predictive alignment loss (HPA). AS improves success rates by 0.8 and 2.43 percentage points on LIBERO and RoboTwin, respectively. Adding HPA on top of AS yields further gains of 0.3 and 1.36 percentage points. The modest gains on LIBERO may reflect its relatively simple tasks and a baseline success rate of 97.7\%, which is already close to saturation and leaves limited room for improvement. On the larger-scale RoboTwin benchmark, AS provides the larger incremental improvement, while HPA further raises the success rate from 92.81\% to 94.17\%. These results support the complementary benefits of exposing trajectory-level context through AS and directly aligning intermediate video features with action trajectories through HPA.
\begin{table}[t]
    \centering
    \caption{\textbf{Component configurations.} We use checkmarks to indicate enabled components.}
    \label{tab:component_ablation}
    \footnotesize
    \setlength{\tabcolsep}{2pt}
    \renewcommand{\arraystretch}{1.05}
    \begin{tabular*}{0.9\columnwidth}{@{\extracolsep{\fill}}l|cccc@{\hspace{5pt}}}
        \toprule
        Method & AS & HPA & LIBERO & RoboTwin \\
        \midrule
        \multirow{3}{*}{AsPa variants} & $\times$ & $\times$ & 97.7 & 90.38\\
        & $\checkmark$ & $\times$ & 98.5 & 92.81 \\
        & $\checkmark$ & $\checkmark$ & \textbf{98.8} & \textbf{94.17} \\
        \bottomrule
    \end{tabular*}
\end{table}

\subsubsection{Alignment Target Analysis}
\label{sec:idm_target_analysis}
We compare direct action regression, action expert embedding prediction, and DCT coefficient prediction with fixed or hierarchical budgets. The fixed setting uses the same coefficient budget $R_k=16$ at all supervised depths, whereas the hierarchical setting increases it with depth. As shown in Table~\ref{tab:idm_target_ablation}, hierarchical DCT achieves 98.8\%, compared with 98.3\% for direct actions and 98.4\% for both embeddings and fixed DCT. This improvement over fixed DCT supports our coarse-to-fine supervision, which progressively expands the range of motion frequencies decoded from video features across network depths.

\begin{table}[t]
    \centering
    \caption{\textbf{IDM target ablation.} Success rates (\%) on LIBERO for different IDM prediction targets. G.T. Action denotes direct supervision using ground-truth actions without hierarchical structure.}
    \label{tab:idm_target_ablation}
    \footnotesize
    \setlength{\tabcolsep}{2pt}
    \renewcommand{\arraystretch}{1.05}
    \begin{tabular*}{\columnwidth}{@{\extracolsep{\fill}}l|cccc@{\hspace{5pt}}}
        \toprule
        Target $\mathbf{y}_{d}^{(k)}$ &G.T. Action &Embedding & Fixed DCT & Hierarchical DCT
          \\
        \midrule
        Success rate & 98.3 & 98.4 & 98.4 & \textbf{98.8} \\
        \bottomrule
    \end{tabular*}
\end{table}

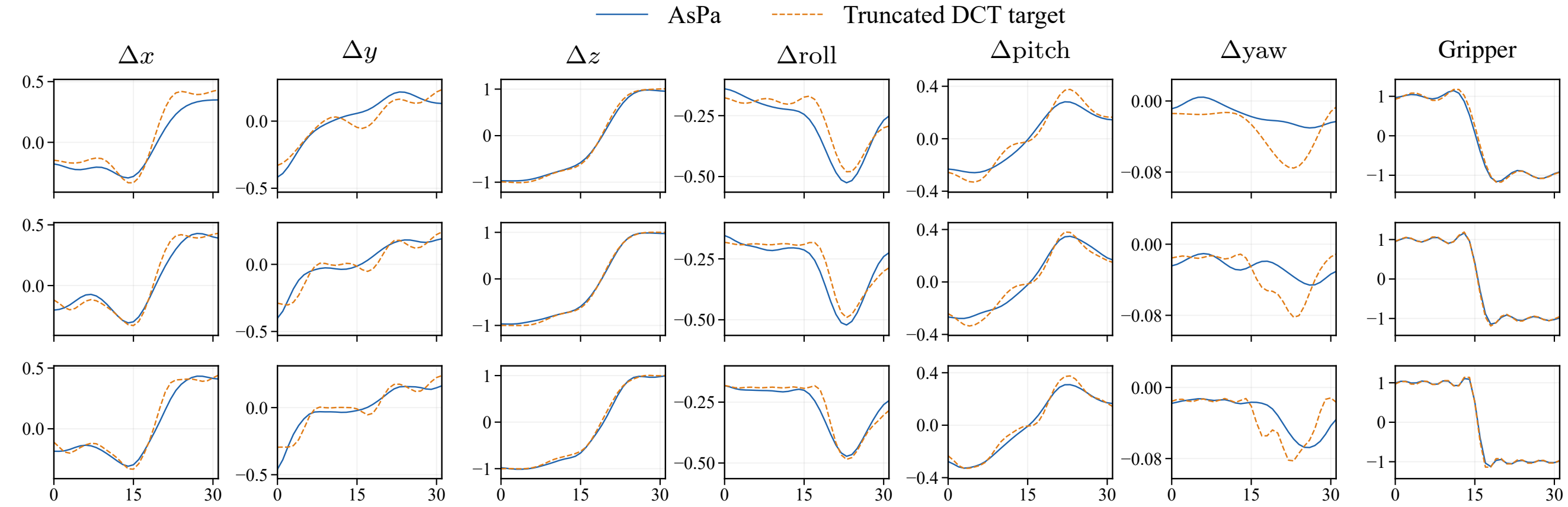
\begin{figure*}[!t]
    \centering
    \setlength{\unitlength}{\textwidth}
    \captionsetup{skip=6pt}
    \begin{picture}(1,0.345051)
        \put(0,0){\includegraphics[width=\textwidth,trim={0 12bp 0 8bp},clip]{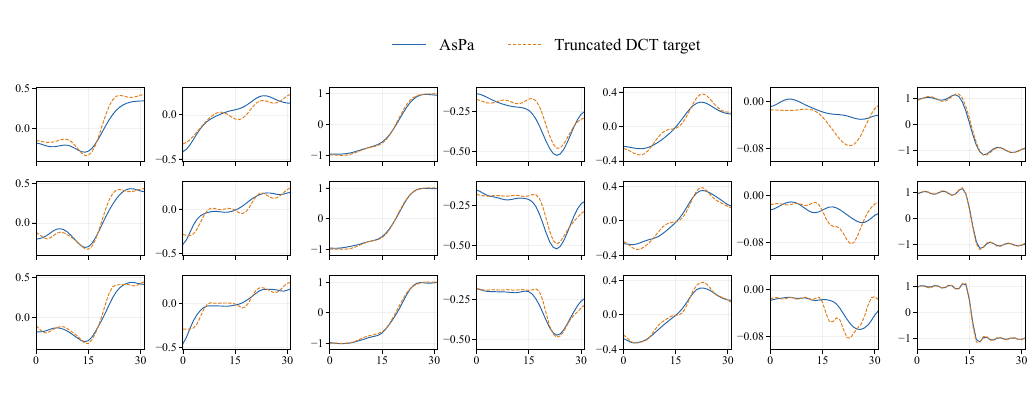}}
        \put(0.087347,0.286758){\makebox(0,0)[b]{\footnotesize $\Delta x$}}
        \put(0.229731,0.286758){\makebox(0,0)[b]{\footnotesize $\Delta y$}}
        \put(0.372116,0.286758){\makebox(0,0)[b]{\footnotesize $\Delta z$}}
        \put(0.514500,0.286758){\makebox(0,0)[b]{\footnotesize $\Delta\mathrm{roll}$}}
        \put(0.656884,0.286758){\makebox(0,0)[b]{\footnotesize $\Delta\mathrm{pitch}$}}
        \put(0.799269,0.286758){\makebox(0,0)[b]{\footnotesize $\Delta\mathrm{yaw}$}}
        \put(0.941653,0.286758){\makebox(0,0)[b]{\footnotesize Gripper}}
    \end{picture}
    \caption{\textbf{Action trajectory reconstructions on LIBERO.} We visualize the action waveforms over the prediction horizon starting from the LIBERO frame shown in Figure~\ref{fig:layerwise_idm_attention}. Blue solid curves show reconstructions from predicted DCT coefficients, while orange dashed curves show ground-truth actions reconstructed using the same coefficient truncation. Rows correspond to layers 8, 16, and 24 with 8, 12, and 16 retained coefficients, respectively.}
    \label{fig:layerwise_action_waveforms}
\end{figure*}

\subsection{World Model Prediction Quality}
\label{sec:visual_prediction_quality}
We evaluate the gap between prediction and execution for AsPa, Fast-WAM, and DreamZero on LIBERO-10 by comparing the predicted frame with the simulator observation obtained after executing the full 32-step action horizon. Our DreamZero implementation uses the 5B version provided in the official codebase. We report MSE, LPIPS, SSIM, and PSNR~\cite{zhang2018unreasonable} on successful rollouts to assess agreement at the pixel, perceptual, and structural levels. Table~\ref{tab:visual_prediction_quality} shows that AsPa matches or outperforms the other methods across all four metrics, suggesting a smaller gap between visual prediction and action execution.
\begin{table}[t]
    \centering
    \caption{\textbf{Visual prediction quality.} All models are based on the Wan2.2 TI2V 5B model. F.S. denotes flow steps, counted as video denoiser forward evaluations.}
    \label{tab:visual_prediction_quality}
    \footnotesize
    \setlength{\tabcolsep}{1pt}
    \renewcommand{\arraystretch}{1.05}
    \begin{tabular*}{\columnwidth}{@{\extracolsep{\fill}}l|ccccc@{\hspace{3pt}}}
        \toprule
        Method & \shortstack{F.S.} & MSE $\downarrow$ & LPIPS $\downarrow$ & SSIM $\uparrow$ & PSNR $\uparrow$ \\
        \midrule
        Fast-WAM~\cite{yuan2026fast} & 10 & 0.00262 & \textbf{0.0333} & 0.9195 & 27.06 \\
        DreamZero~\cite{ye2026world} & 8 & 0.00367 & 0.0767 & 0.8592 & 25.05 \\
        \midrule
        AsPa w/o AS \& HPA & 2 & 0.00398 & 0.0416 & 0.9016 & 25.29 \\
        \textbf{AsPa (ours)} & 2 & \textbf{0.00257} & \textbf{0.0333} & \textbf{0.9210} & \textbf{27.21} \\
        \bottomrule
    \end{tabular*}
\end{table}
\begin{table}[t]
	\centering
	\caption{\textbf{Inference efficiency.} Latency per action planning for AsPa and other methods under different inference modes on LIBERO.}
	\label{tab:aspa_inference_efficiency}
	\footnotesize
	\setlength{\tabcolsep}{1pt}
	\renewcommand{\arraystretch}{1.05}
	\begin{tabular*}{\columnwidth}{@{\extracolsep{\fill}}l|cccc@{\hspace{5pt}}}
		\toprule
		Method & \shortstack{Mode} & \shortstack{Video steps} & \shortstack{Action steps} & \shortstack{Latency} \\
		\midrule
		LingBot-VA~\cite{lingbot-va2026} & Sequential & 20 & 50 & $2955.34$ ms \\
		DreamZero~\cite{ye2026world} & Synchronous & 8 & 8 & $536.66$ ms \\
		\midrule
		\multirow{2}{*}{\textbf{AsPa (ours)}}& Sequential & 2 & 10 & $183.52$ ms \\
		& Asynchronous & 2 & 10 & $\textbf{142.56}$ ms \\
		\bottomrule
	\end{tabular*}
\end{table}

\subsection{Efficiency Analysis}
\label{sec:efficiency_analysis}
We use 2 video flow steps and 10 action flow steps for AsPa in all experiments. We compare latency across methods and their inference configurations: sequential, synchronous joint, and asynchronous joint. Sequential inference completes video denoising before generating actions, while synchronous joint inference updates both streams at each step. Asynchronous joint inference allows independent denoising schedules.
We use sequential inference on RoboTwin for better control performance, and asynchronous joint inference for all remaining benchmarks.
Latency is measured on an NVIDIA GeForce RTX 5090 GPU with an Intel 6530 CPU (14 cores, 2.1 GHz) and 64 GB of RAM. Table~\ref{tab:aspa_inference_efficiency} shows that sequential inference also achieves low latency, although asynchronous joint inference remains the fastest among the evaluated configurations.

\subsection{Real-World Experiments}
\label{sec:real_world_experiments}
\begin{figure}[t]
	\centering
	
	\setlength{\tabcolsep}{0pt}
	\begin{tabular}{@{}c@{\hspace{1pt}}c@{\hspace{1pt}}c@{\hspace{1pt}}c@{}}
		\includegraphics[width=\dimexpr(\columnwidth-3pt)/4\relax,trim={80bp 0bp 80bp 0bp},clip]{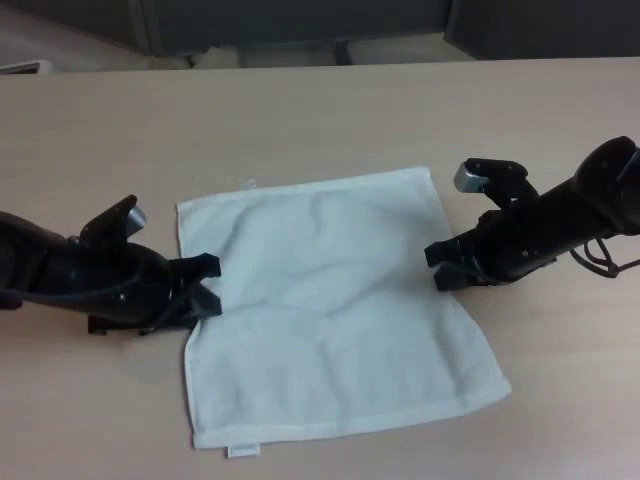} &
		\includegraphics[width=\dimexpr(\columnwidth-3pt)/4\relax,trim={80bp 0bp 80bp 0bp},clip]{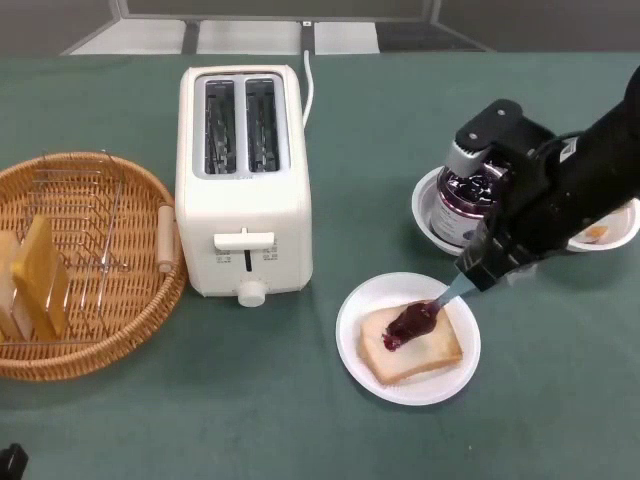} &
		\includegraphics[width=\dimexpr(\columnwidth-3pt)/4\relax,trim={80bp 0bp 80bp 0bp},clip]{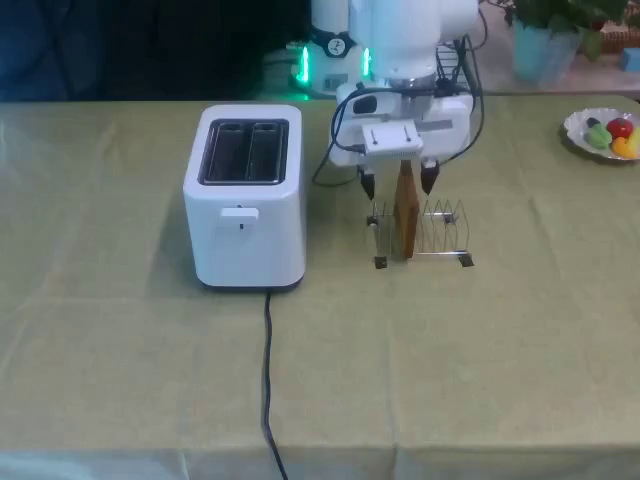} &
		\includegraphics[width=\dimexpr(\columnwidth-3pt)/4\relax,trim={80bp 0bp 80bp 0bp},clip]{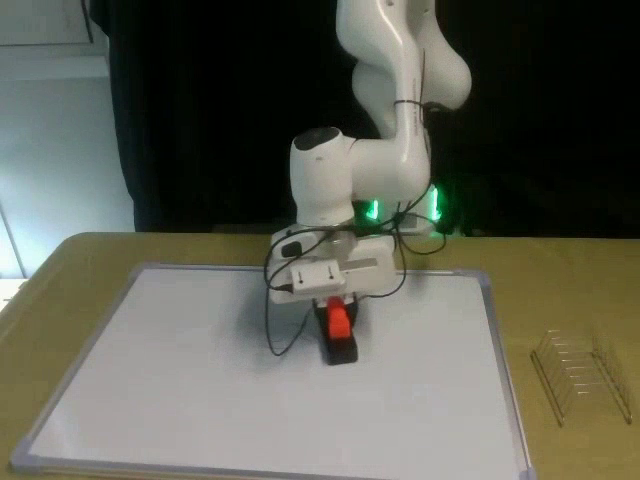} \\
		\footnotesize \shortstack{(1) Fold towel} & \footnotesize \shortstack{(2) Spread jam} & \footnotesize \shortstack{(3) Insert toast} & \footnotesize \shortstack{(4) Wipe board}
	\end{tabular}
	\caption{\textbf{Example real-world tasks.} Piper performs (1) towel folding and (2) jam spreading; Franka performs (3) toast insertion and (4) whiteboard wiping. These tasks cover bimanual coordination, tool use, precise placement, and contact-rich manipulation.}
	\label{fig:real_world_task_sequences}
\end{figure}

We evaluate AsPa on two real-world platforms: a dual-arm AgileX Piper and a single-arm Franka Research 3. Piper uses 14-dimensional joint-angle actions and three camera views: one overhead and two wrist views. Franka uses six-dimensional end-effector (EEF) pose commands and one gripper command, with two camera views: one overhead and one wrist view.
Figure~\ref{fig:real_world_task_sequences} illustrates the four tasks in our experiments. Piper performs towel folding and jam spreading. For towel folding, the two arms coordinate to grasp and fold the deformable towel. For jam spreading, the robot places toast on a plate, collects jam with a utensil, and spreads it over the toast. Franka performs toast insertion and whiteboard wiping. For toast insertion, it picks up a slice of toast and places it into the toaster slot. For whiteboard wiping, it grasps an eraser and moves it over the markings to remove them.

We collect about 100 demonstration episodes per task and compare AsPa with DreamZero and Fast-WAM. For each method, we run 20 trials per task, varying the lighting conditions and initial states across trials to estimate success rates.
Table~\ref{tab:real_world_results} shows that AsPa achieves competitive performance with limited demonstrations. DreamZero achieves lower success rates than AsPa on all four tasks.
On the bimanual tasks, AsPa outperforms both baselines, suggesting that modeling cross-channel relationships may benefit coordination between the two arms. On Franka, AsPa also performs consistently across both tasks, showing that it remains effective with fewer control channels.

\begin{table}[t]
	\centering
	\caption{\textbf{Real-world performance.} Success rates (\%) over 20 trials per task under varying lighting conditions and initial states.}
	\label{tab:real_world_results}
	\footnotesize
	\setlength{\tabcolsep}{2pt}
	\renewcommand{\arraystretch}{1.05}
	\begin{tabular*}{\columnwidth}{@{\extracolsep{\fill}}l|ccccc@{}}
		\toprule
		\multirow{2}{*}[-2pt]{Method} & \multicolumn{2}{c}{Piper} & \multicolumn{2}{c}{Franka} & \\
		\cmidrule(lr){2-3} \cmidrule(lr){4-5}
		& \shortstack{Fold towel} & \shortstack{Spread jam} & \shortstack{Insert toast} & \shortstack{Wipe board} & Avg. \\
		\midrule
		DreamZero~\cite{ye2026world} & 0 & 0 & 10 & 30 & 10.0 \\
		Fast-WAM~\cite{yuan2026fast} & 20 & 30 & 65 & 100 & 53.8 \\
		\textbf{AsPa (ours)} & 30 & 40 & 90 & 100 & 65.0 \\
		\bottomrule
	\end{tabular*}
\end{table}

\subsection{Hierarchical Alignment Analysis}
\label{sec:hierarchical_alignment_analysis}
\begin{figure}[t]
    \centering
    \setlength{\tabcolsep}{0pt}
    \renewcommand{\arraystretch}{1}
    \newcommand{\aspaattnsize}{\dimexpr(\columnwidth-48pt)/3\relax}
    \begin{tabular}{@{}c@{\hspace{12pt}}c@{\hspace{12pt}}c@{}}
        \multicolumn{3}{@{}l@{}}{\footnotesize LIBERO} \\
        \includegraphics[width=\aspaattnsize,height=\aspaattnsize]{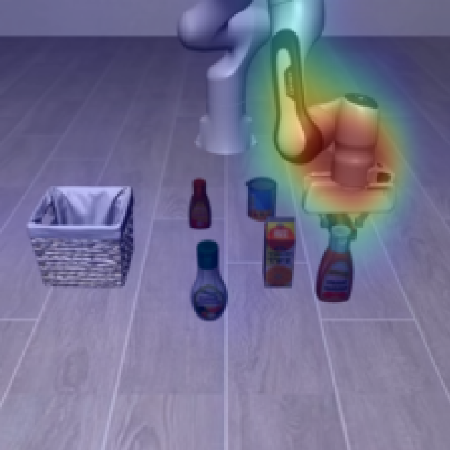} &
        \includegraphics[width=\aspaattnsize,height=\aspaattnsize]{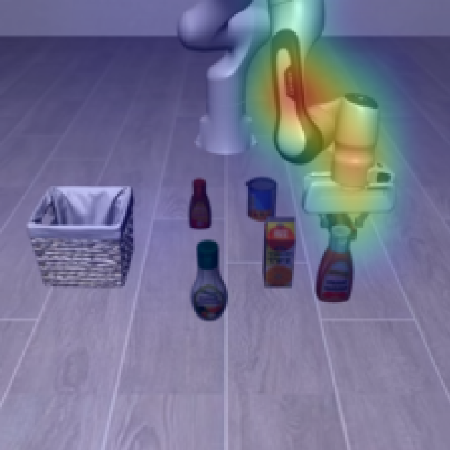} &
        \includegraphics[width=\aspaattnsize,height=\aspaattnsize]{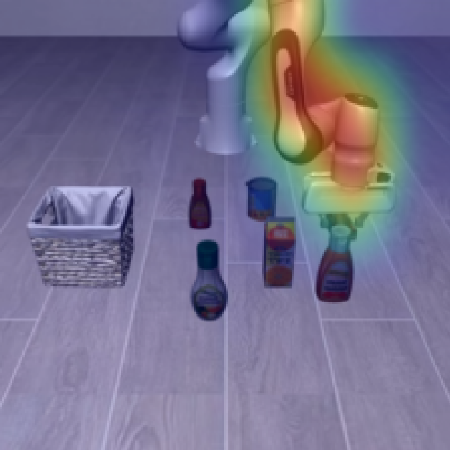} \\
        \multicolumn{3}{@{}l@{}}{\footnotesize Spread jam} \\
        \includegraphics[width=\aspaattnsize,height=\aspaattnsize,trim={26.64bp 210.816bp 753.84bp 48.096bp},clip]{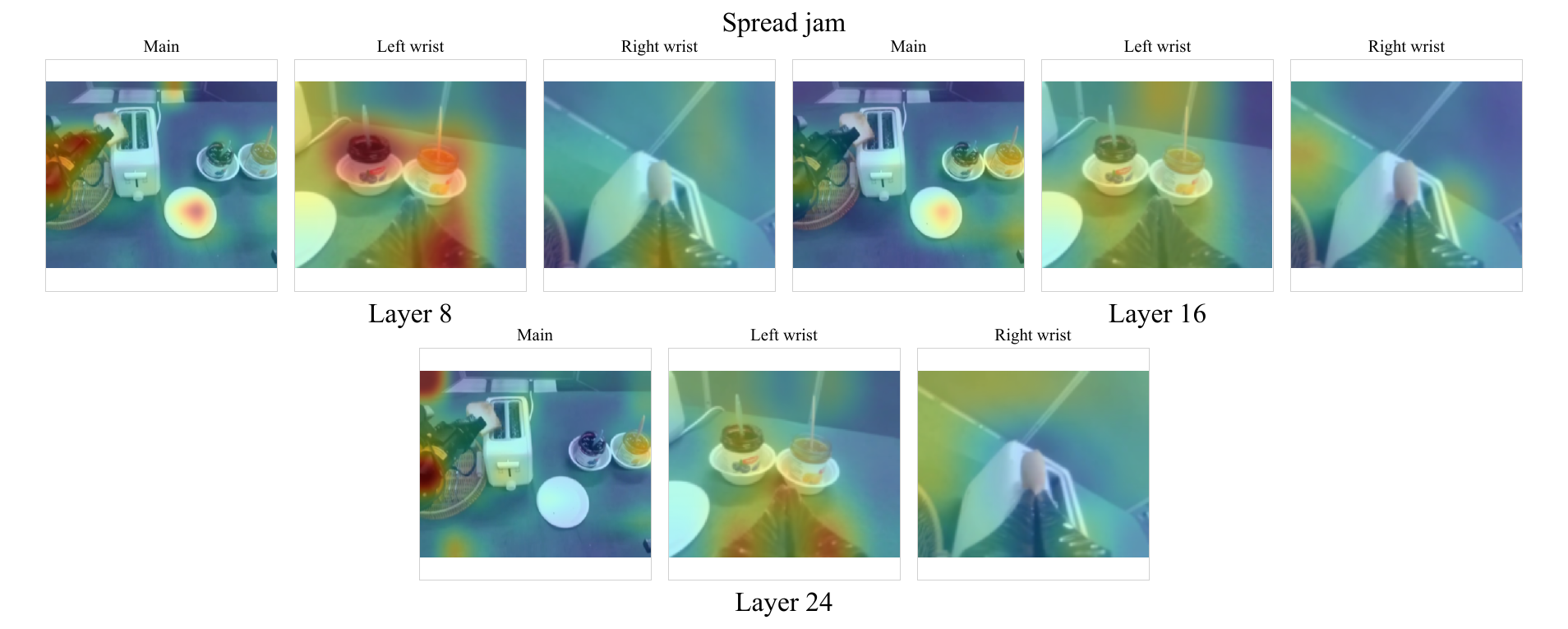} &
        \includegraphics[width=\aspaattnsize,height=\aspaattnsize,trim={462.96bp 210.816bp 317.52bp 48.096bp},clip]{figures/real_world_idm_attention/jam_frame57.pdf} &
        \includegraphics[width=\aspaattnsize,height=\aspaattnsize,trim={244.8bp 42.336bp 535.68bp 216.576bp},clip]{figures/real_world_idm_attention/jam_frame57.pdf} \\
        \multicolumn{3}{@{}l@{}}{\footnotesize Insert toast} \\
        \includegraphics[width=\aspaattnsize,height=\aspaattnsize,trim={26.64bp 28.8bp 753.84bp 34.56bp},clip]{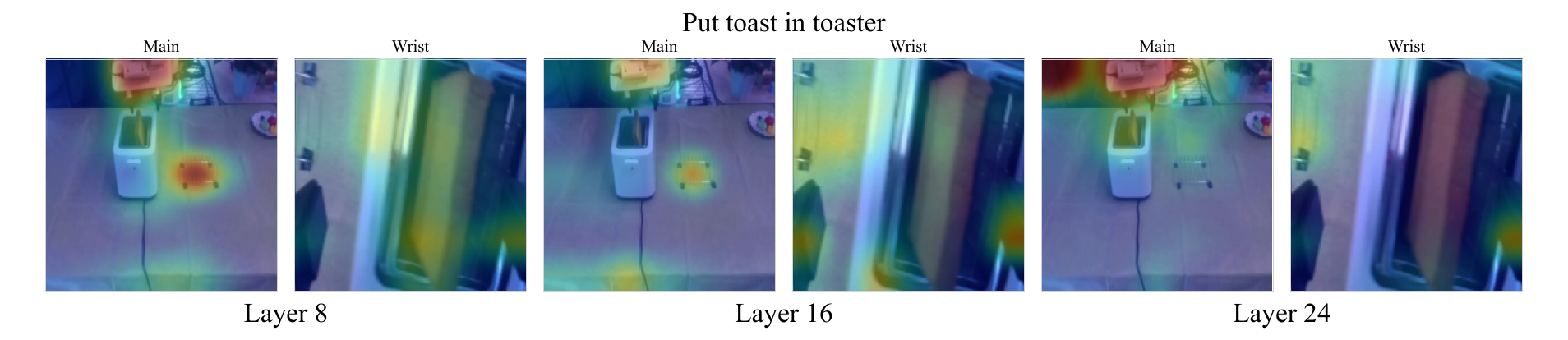} &
        \includegraphics[width=\aspaattnsize,height=\aspaattnsize,trim={317.52bp 28.8bp 462.96bp 34.56bp},clip]{figures/real_world_idm_attention/toaster_frame132.pdf} &
        \includegraphics[width=\aspaattnsize,height=\aspaattnsize,trim={608.4bp 28.8bp 172.08bp 34.56bp},clip]{figures/real_world_idm_attention/toaster_frame132.pdf} \\
        \footnotesize (a) Layer 8 &
        \footnotesize (b) Layer 16 &
        \footnotesize (c) Layer 24 \\
    \end{tabular}
    \caption{\textbf{IDM cross-attention maps.} Main-view IDM cross-attention maps for LIBERO, jam spreading, and toast insertion. Columns correspond to video-stream layers 8, 16, and 24.}
    \label{fig:layerwise_idm_attention}
\end{figure}

For visualization, we reconstruct action trajectories from each IDM’s predicted coefficients using the inverse DCT~\cite{strang1999discrete}. We compare these trajectories with reference reconstructions from ground-truth actions using the same coefficient truncation. Figure~\ref{fig:layerwise_action_waveforms} illustrates the resulting hierarchy: shallow targets capture overall motion trends, while deeper targets incorporate finer temporal variations through additional DCT coefficients. The blue curves show reconstructions from the directly predicted coefficients and track the target waveforms as additional frequency components are included. This hierarchy assigns different levels of motion detail to different network depths, encouraging shallow features to capture broad trajectory structure and deeper features to resolve finer variations.
Figure~\ref{fig:layerwise_idm_attention} visualizes cross-attention between IDM action queries and main-view visual keys on LIBERO, jam spreading on Piper, and toast insertion on Franka. Attention shifts across layers under coarse-to-fine trajectory supervision, revealing depth-dependent spatial patterns. Real-world examples also show attention sinks near image boundaries, which may be related to noise and background clutter.

\subsection{Analysis and Generality of Action Structuring}
\label{sec:action_structuring_generality}
\begin{figure}[t]
	\centering
	\includegraphics[width=0.8\linewidth]{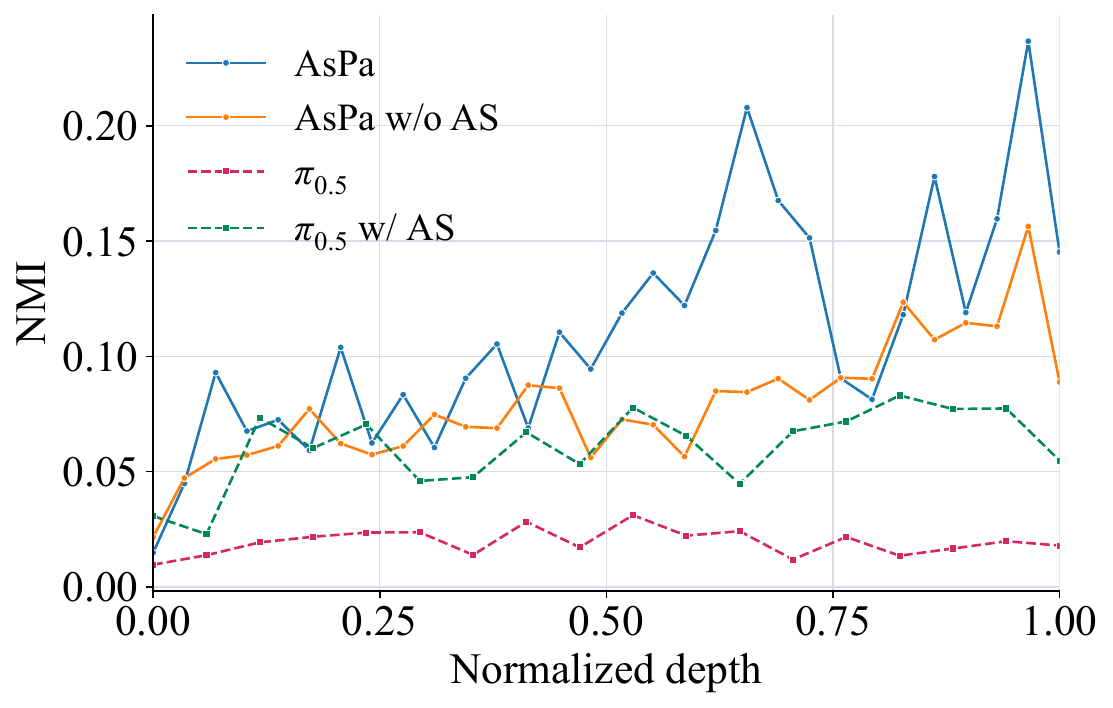}
	\caption{\textbf{Action-to-visual NMI.} We compute layer-wise NMI between action queries and visual keys for AsPa and $\pi_{0.5}$, with and without action structuring. Network depth is normalized to account for different numbers of layers.}
	\label{fig:layerwise_nmi}
\end{figure}

We examine how action structuring affects visual attention through normalized mutual information (NMI). On LIBERO~\cite{liu2023libero}, we measure layer-wise NMI between action queries and visual keys~\cite{kvalseth2017normalized} for AsPa and $\pi_{0.5}$~\cite{intelligence2025pi_}, with and without AS. Higher NMI indicates more query-dependent visual attention. To remove the influence of pretrained action weights, we reinitialize the action expert in both $\pi_{0.5}$ variants and freeze the VLM backbone. Figure~\ref{fig:layerwise_nmi} shows that action structuring yields higher NMI for $\pi_{0.5}$ across all plotted layers. For AsPa, the gap between variants changes with depth. These scores describe how attention patterns vary across action queries, suggesting that action structuring encourages individual control trajectories to attend to different visual information.
\begin{table}[t]
	\centering
	\caption{\textbf{Generality of action structuring.} LIBERO success rates (\%) with and without AS. Both $\pi_{0.5}$ variants use a reinitialized action expert with a frozen VLM backbone.}
	\label{tab:action_structuring_ablation}
	\footnotesize
	\setlength{\tabcolsep}{1.5pt}
	\renewcommand{\arraystretch}{1.02}
	\begin{tabular*}{\columnwidth}{@{\extracolsep{\fill}}l|cccccc@{\hspace{5pt}}}
		\toprule
		Method & Spatial & Object & Goal & Long & Avg. & Gain \\
		\midrule
		$\pi_{0.5}$~\cite{intelligence2025pi_} & 89.2 & 91.2 & 88.2 & 60.0 & 82.15 & \multirow{2}{*}{+8.40} \\
		\quad w/ AS & 94.2 & 98.4 & 92.2 & 77.4 & \textbf{90.55} & \\
		\midrule
		Fast-WAM~\cite{yuan2026fast} & 98.2 & 100.0 & 97.0 & 95.2 & 97.60 & \multirow{2}{*}{+0.30} \\
		\quad w/ AS & 98.2 & 98.8 & 97.2 & 97.4 & \textbf{97.90} & \\
		\midrule
		DreamZero~\cite{ye2026world} & 97.4 & 96.8 & 86.2 & 85.2 & 91.40 & \multirow{2}{*}{+3.45} \\
		\quad w/ AS & 97.2 & 96.2 & 94.2 & 91.8 & \textbf{94.85} & \\
		\bottomrule
	\end{tabular*}
\end{table}
We then evaluate whether action structuring improves control performance across different architectures. We compare $\pi_{0.5}$, Fast-WAM, and DreamZero with and without action structuring on LIBERO, using their official codebases. Within each backbone, both variants are trained and evaluated under identical settings, differing only in action token organization.
As shown in Table~\ref{tab:action_structuring_ablation}, action structuring improves average success rates by 8.40, 0.30, and 3.45 percentage points for $\pi_{0.5}$, Fast-WAM, and DreamZero, respectively. The smaller gain on Fast-WAM should be considered alongside its already high baseline success rate. These improvements across all three backbones support the applicability of structured action tokens to both VLA and WAM policies.

\section{Conclusion}
\label{sec:conclusion}
We presented AsPa, a world action model combining trajectory-structured action tokens with hierarchical predictive alignment. Unlike timestep tokenization, which mixes channels at each step, AsPa encodes each channel's full-horizon waveform as a single token for cross-channel attention. Auxiliary inverse dynamics models decode DCT coefficients from intermediate video features, with increasing budgets extending supervision from broad motion trends to finer temporal variations. Across simulation and real-world tasks, AsPa achieves 98.8\% on LIBERO and 94.17\% on RoboTwin while improving robustness and real-robot performance. Future work will explore hybrid time-frequency supervision with tactile feedback for contact manipulation.

\section*{LLM Usage Statement}
We used OpenAI (ChatGPT / GPT) for reviewer-style feedback on the full manuscript or major portions of it. We report Assist for writing and editing, related work and citations, experimental design, execution and analysis, and visual materials; Generate for code and implementation reviewed, edited, or approved by the authors; and None for synthetic data, dataset creation, annotation, or research ideas, hypotheses, claims, and conclusions. The authors take full responsibility for all submitted content.

{\small
\bibliographystyle{aspa_ieeenat_fullname}
\bibliography{references}}

\clearpage
\appendix
\twocolumn[{\centering\LARGE\bfseries Appendix\par\vspace{1em}}]
\setcounter{table}{0}
\setcounter{figure}{0}
\setcounter{equation}{0}
\renewcommand{\theHtable}{appendix.\arabic{table}}
\renewcommand{\theHfigure}{appendix.\arabic{figure}}
\renewcommand{\theHequation}{appendix.\arabic{equation}}
\renewcommand{\thetable}{S\arabic{table}}
\renewcommand{\thefigure}{S\arabic{figure}}
\renewcommand{\theequation}{S\arabic{equation}}
Section~\ref{app:notation} defines the notation.  Section~\ref{app:theoretical_foundations} analyzes the action structuring and hierarchical predictive alignment. Section~\ref{app:reproducibility} describes training and evaluation. Section~\ref{app:extended_ablations} reports supplementary experiments, and Section~\ref{app:diagnostics} examines trajectory reconstruction and attention. Section~\ref{app:real_world_rollout_cases} illustrates successes and failures on the real-world tasks.

\section{Notation}
\label{app:notation}
Table~\ref{tab:notation} summarizes the notation used in the main paper.
It covers policy inputs, flow-matching variables, and the trajectory targets for predictive alignment.
\begin{table}[htbp]
    \centering
    \caption{\textbf{Notation for AsPa.} Hats denote predictions.}
    \label{tab:notation}
    \footnotesize
    \setlength{\tabcolsep}{4pt}
    \begin{tabularx}{\columnwidth}{@{}p{0.2\columnwidth}X@{}}
        \toprule
        Symbol & Meaning \\
        \midrule
        $t, H, D$ & Control step, prediction horizon, and number of control channels. \\
        $\mathbf{v}_t, \mathbf{v}_{t+1:t+H}$ & Current observation and future video. \\
        $\mathbf{s}_t, \mathcal{I}, \mathcal{C}_t$ & Proprioceptive state, task instruction, and conditioning context. \\
        $\mathbf{a}_{t+1:t+H}$ & Action chunk of size $D\times H$. \\
        $\mathbf{c}_d, \mathbf{c}_{1:D}$ & The $H$-step trajectory for channel $d$ and the matrix of all $D$ trajectories. \\
        $\mathbf{z}, \mathbf{z}_{\tau_v}$ & Clean and noisy latents for future video. \\
        $\mathbf{x}, \mathbf{x}_{\tau}, \boldsymbol{\epsilon}$ & Clean target, noisy sample, and Gaussian noise. \\
        $\boldsymbol{\epsilon}_a,\boldsymbol{\epsilon}_v$ & Gaussian noise for the action and video streams. \\
        $\tau_a, \tau_v$ & Action and video noise levels. \\
        $f_\theta, \hat{\mathbf{u}}_\tau$ & Joint predictor and predicted velocity. \\
        $N$ & Number of backbone layers. \\
        $K, \ell_k$ & Number of auxiliary IDMs and depth of IDM $k$. \\
        $M, \mathbf{f}_{1:M}^{(\ell_k)}$ & Number of future tokens and their features at depth $\ell_k$. \\
        $R_k$ & Number of DCT coefficients retained by IDM $k$. \\
        $\mathbf{y}_d^{(k)}, \hat{\mathbf{y}}_d^{(k)}$ & DCT target and prediction in $\mathbb{R}^{R_k}$. \\
        \bottomrule
    \end{tabularx}
\end{table}
\section{Analysis of AsPa}
\label{app:theoretical_foundations}
AsPa uses each channel's $H$-step trajectory to form an action token and supervise the video model. We examine which control values interact in a self-attention score under action structuring, then show how the discrete cosine transform budget sets the range of motion frequencies each auxiliary IDM must predict.

\subsection{How Action Structuring Shapes Attention}
\label{app:one_attention_score}
Each column $\mathbf{a}_{t+h}$ of the action chunk $\mathbf{a}_{t+1:t+H}$ contains all control commands at step $t+h$. Each row $\mathbf{c}_d^\top$ contains the trajectory of channel $d$ over all $H$ steps.
Consider a clean chunk and one head in the first action self-attention layer. With biases and normalization omitted, $W_t \in \mathbb{R}^{D \times D}$ and $W_c \in \mathbb{R}^{H \times H}$ are the effective bilinear attention matrices for timestep and trajectory tokens, respectively. The pre-softmax scores are:
\begin{equation}
    \begin{aligned}
        s^{\mathrm{time}}_{hj}
            &= \mathbf{a}_{t+h}^{\top} W_t\,\mathbf{a}_{t+j}= \sum_{d,e=1}^{D}(W_t)_{de}\,a_{t+h,d}\,a_{t+j,e},\\
        s^{\mathrm{traj}}_{de}
            &= \mathbf{c}_d^{\top} W_c\,\mathbf{c}_e= \sum_{h,j=1}^{H}(W_c)_{hj}\,a_{t+h,d}\,a_{t+j,e}.
    \end{aligned}
    \label{eq:app_token_pair_scores}
\end{equation}
A timestep score fixes a pair of steps $(h,j)$ and sums over channel pairs. A trajectory score fixes a pair of channels $(d,e)$ and sums over step pairs. With trajectory tokens, a single attention score can link changes in different control channels even when they occur at different times. With timestep tokens, the same interaction is distributed across scores for different pairs of timesteps.

\subsection{Coarse-to-Fine Frequency Supervision}
\label{app:dependence_alignment}
Let $\mathbf{b}_0,\ldots,\mathbf{b}_{H-1}$ be the orthonormal basis vectors of DCT, ordered by increasing frequency~\cite{strang1999discrete}. The coefficient of mode $r$ for channel $d$ is $y_{d,r}=\mathbf{b}_r^\top\mathbf{c}_d$. At depth $\ell_k$, the auxiliary IDM uses a learned query for channel $d$ to predict $\mathbf{y}_d^{(k)}=[y_{d,0},\ldots,y_{d,R_k-1}]^\top$ from the future video features $\mathbf{f}_{1:M}^{(\ell_k)}$. Increasing $R_k$ preserves the lower-frequency targets and adds higher frequencies up to $(R_k-1)/(2H)$ cycles per action step.

\paragraph{What each depth must distinguish.}
Consider two trajectories for channel $d$ with $\mathbf{c}'_d-\mathbf{c}_d=\delta\mathbf{b}_m$. Coefficient $r$ changes by $\delta\,\mathbf{b}_r^\top\mathbf{b}_m$, so by orthonormality only coefficient $m$ changes. At depth $\ell_k$, the corresponding targets $\mathbf{y}$ and $\mathbf{y}'$ therefore satisfy:
\begin{equation}
    \|\mathbf{y}'-\mathbf{y}\|_1 =
    \begin{cases}
        0, & m\ge R_k,\\
        |\delta|, & m<R_k.
    \end{cases}
    \label{eq:app_dct_target_difference}
\end{equation}
For example, changing mode $m=10$ leaves an eight-coefficient target unchanged and shifts one entry of a twelve-coefficient target by $\delta$.

To relate this target difference to prediction error, let $\hat{\mathbf{y}}$ and $\hat{\mathbf{y}}'$ denote the corresponding predictions. The triangle inequality gives:
\begin{equation}
    \begin{aligned}
        \|\hat{\mathbf{y}}'-\hat{\mathbf{y}}\|_1
        &\ge \|\mathbf{y}'-\mathbf{y}\|_1 -\|\hat{\mathbf{y}}-\mathbf{y}\|_1-\|\hat{\mathbf{y}}'-\mathbf{y}'\|_1 .
    \end{aligned}
    \label{eq:app_readout_separation}
\end{equation}
With fixed queries, identical video features yield identical predictions. For $m<R_k$, Eqs.~\eqref{eq:app_dct_target_difference} and~\eqref{eq:app_readout_separation} then give an $\ell_1$ error of at least $|\delta|/2$ for one of the two trajectories. To reduce both errors below this bound, the features must distinguish the trajectories using motion cues in the sampled frames.

\paragraph{Choosing and interpreting the budgets.}
To interpret a coefficient budget $R_k$, we apply the same truncated inverse DCT to the predicted and ground-truth coefficients. This yields the predicted trajectory and the corresponding reference reconstruction:
\begin{equation}
    \hat{\mathbf{c}}_d^{(k)} = \sum_{r=0}^{R_k-1}\hat y_{d,r}^{(k)}\mathbf{b}_r,
    \quad
    \tilde{\mathbf{c}}_d^{[R_k]} = \sum_{r=0}^{R_k-1}y_{d,r}\mathbf{b}_r .
    \label{eq:app_inverse_dct}
\end{equation}
The two reconstructions differ only through prediction error in the retained modes. The reference reconstruction differs from the full trajectory only through truncation error, which guides the choice of budgets in Section~\ref{app:dct_analysis}.

\section{Implementation and Evaluation Details}
\label{app:reproducibility}
\subsection{Data and Preprocessing}
\label{app:data_processing}
\paragraph{Training window.}
At step $t$, each training window pairs the current observation, state, and instruction with the next $H=32$ actions. Over that window, we sample the current frame and every fourth future frame. The VAE encodes these frames into one current latent $\mathbf{z}_t$ and future latents $\mathbf{z}_{t+1:t+H}$. Table~\ref{tab:app_training_tokens} gives the resulting token counts.
\begin{table}[htbp]
	\centering
	\caption{\textbf{AsPa tokens per training window.} Resolution is given as height by width.  Each action token represents one valid control channel over a chunk.}
	\label{tab:app_training_tokens}
	\footnotesize
	\setlength{\tabcolsep}{2pt}
	\begin{tabular*}{\columnwidth}{@{\extracolsep{\fill}}lcccc@{}}
		\toprule
		Source & Resolution (px) & Current tokens & Future tokens & Action tokens \\
		\midrule
		LIBERO  & $224\times448$ & 98  & 196 & 7  \\
		RoboTwin & $384\times320$ & 120 & 240 & 14 \\
		RoboCasa & $224\times672$ & 147 & 294 & 7  \\
		Franka   & $224\times448$ & 98  & 196 & 7  \\
		Piper    & $384\times320$ & 120 & 240 & 14 \\
		\bottomrule
	\end{tabular*}
\end{table}

\paragraph{LIBERO.}
After removing no-op actions, we retain 1,712 demonstrations and 277,713 frames across 40 tasks in the four LIBERO suites (Spatial, Object, Goal, and Long)~\cite{liu2023libero}. We place the third-person and wrist views side by side and train on all four suites for 10,000 steps.

\paragraph{RoboTwin.}
We use 50 Clean and 500 Randomized demonstrations. This gives a total of 27,500 demonstrations and 6,075,103 frames~\cite{chen2025robotwin}. We place the overhead view above the two wrist views to form a T-shaped mosaic and train for 120,000 steps.

\paragraph{RoboCasa.}
We use 24 kitchen tasks following the Cosmos Policy protocol~\cite{robocasa2024,kim2026cosmos}. We arrange the three $224\times224$ camera views side by side and train for 10,000 steps on approximately 1,200 demonstrations. 

\paragraph{Real-world tasks.}
Across the four tasks, we collect 100 demonstrations per task, totaling about four hours of video. The dual-arm AgileX Piper uses joint-angle actions and RoboTwin's three-view layout. The single-arm Franka Research~3 uses six end-effector (EEF) pose components, one gripper command, and LIBERO's two-view layout. We train each policy for 30,000 steps.

\begin{figure*}[t]
	\centering
	\newlength{\aspaappendiximageheight}
	\setlength{\aspaappendiximageheight}{0.13\textwidth}
	\newcommand{\platformpanel}[2]{%
		\begin{minipage}[t]{0.174\textwidth}
			\centering
			{\small\bfseries\strut #1\par}\vspace{2pt}
			\includegraphics[height=\aspaappendiximageheight,trim={#2},clip]{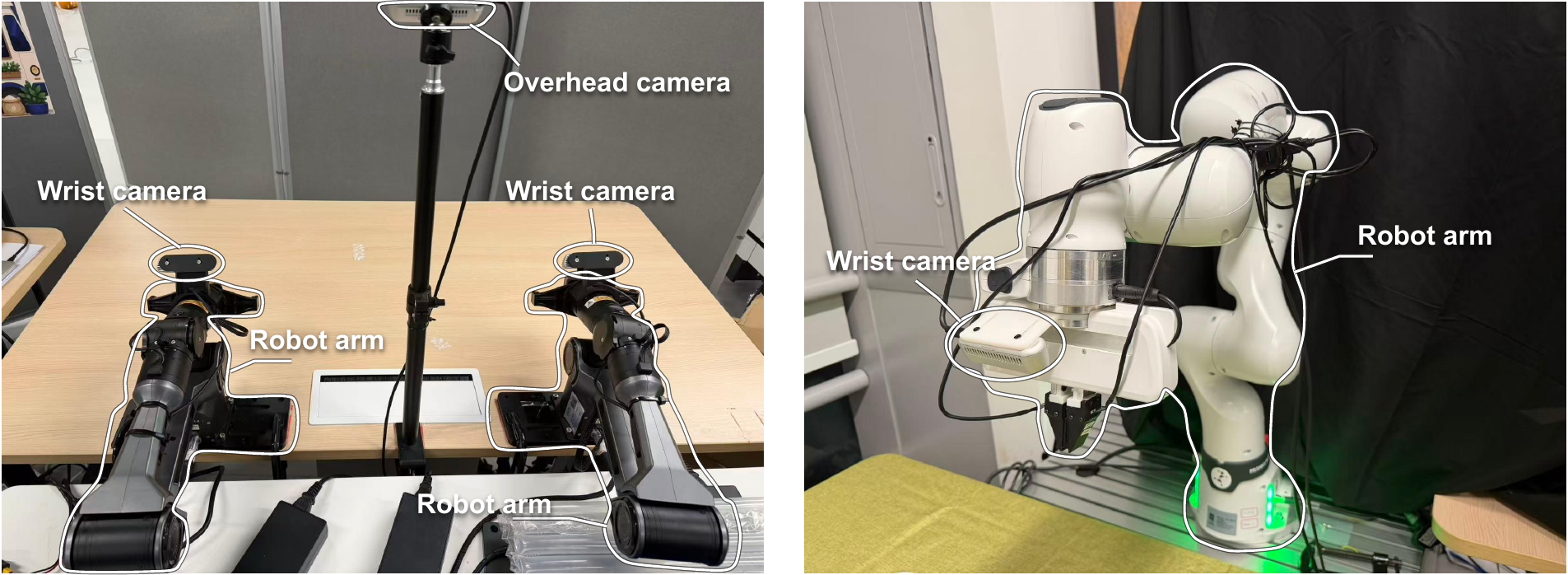}
	\end{minipage}}
	\newcommand{\taskpanel}[5]{%
		\begin{minipage}[t]{0.404\textwidth}
			\centering
			{\small\bfseries\strut #1\par}\vspace{2pt}
			\noindent#3\hfill#4\hfill#5\par
			\vspace{2pt}{\footnotesize\strut #2\par}
	\end{minipage}}
	\noindent\platformpanel{AgileX Piper}{0bp 0bp 468bp 0bp}\hfill
	\taskpanel{(1) Fold towel}{Bimanual deformable-object manipulation}
	{\includegraphics[height=\aspaappendiximageheight,trim={80bp 0bp 80bp 0bp},clip]{figures/real_world_frames/fold_towel/01_cam_high_frame_00098.png}}
	{\includegraphics[height=\aspaappendiximageheight,trim={80bp 0bp 80bp 0bp},clip]{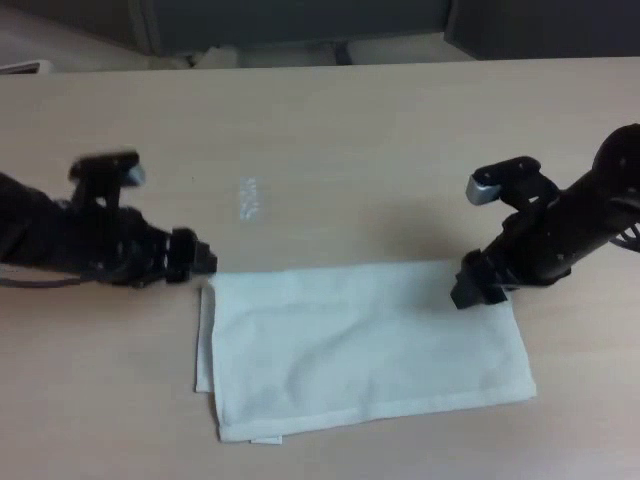}}
	{\includegraphics[height=\aspaappendiximageheight,trim={80bp 0bp 80bp 0bp},clip]{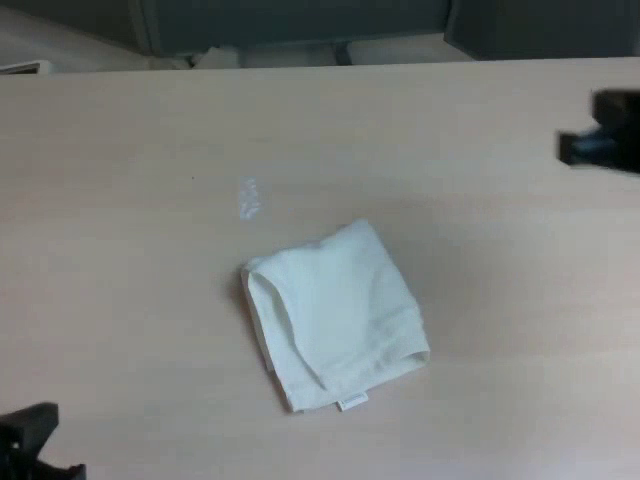}}\hfill
	\taskpanel{(2) Spread jam}{Bimanual tool use and controlled contact}
	{\includegraphics[height=\aspaappendiximageheight,trim={80bp 0bp 80bp 0bp},clip]{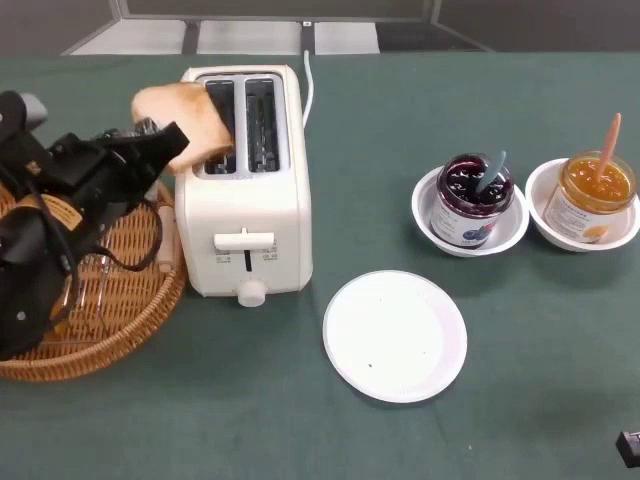}}
	{\includegraphics[height=\aspaappendiximageheight,trim={80bp 0bp 80bp 0bp},clip]{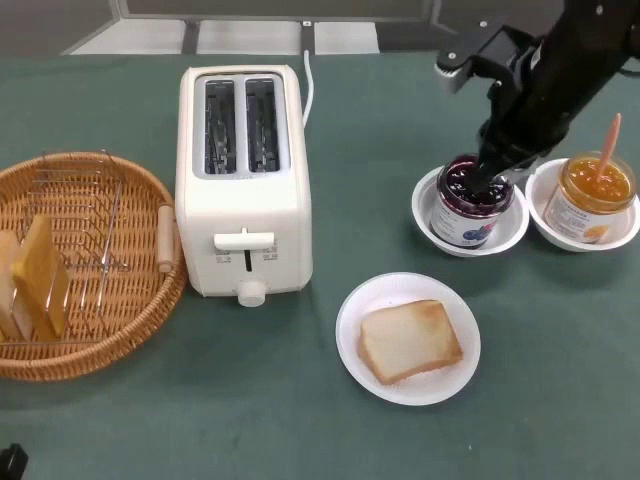}}
	{\includegraphics[height=\aspaappendiximageheight,trim={80bp 0bp 80bp 0bp},clip]{figures/real_world_frames/blueberry_jam/03_cam_high_frame_00452.png}}\par
	\vspace{8pt}
	\noindent\platformpanel{Franka Research 3}{468bp 0bp 0bp 0bp}\hfill
	\taskpanel{(3) Insert toast}{Precise placement into the toaster slot}
	{\includegraphics[height=\aspaappendiximageheight,trim={80bp 0bp 80bp 0bp},clip]{figures/real_world_frames/toaster/01_cam_high_frame_00042.png}}
	{\includegraphics[height=\aspaappendiximageheight,trim={80bp 0bp 80bp 0bp},clip]{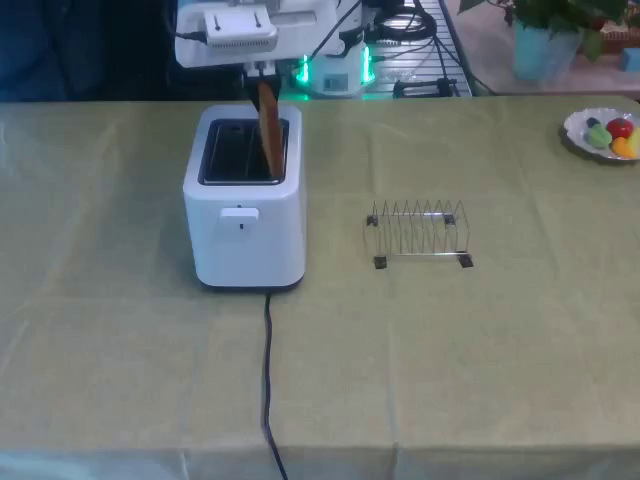}}
	{\includegraphics[height=\aspaappendiximageheight,trim={80bp 0bp 80bp 0bp},clip]{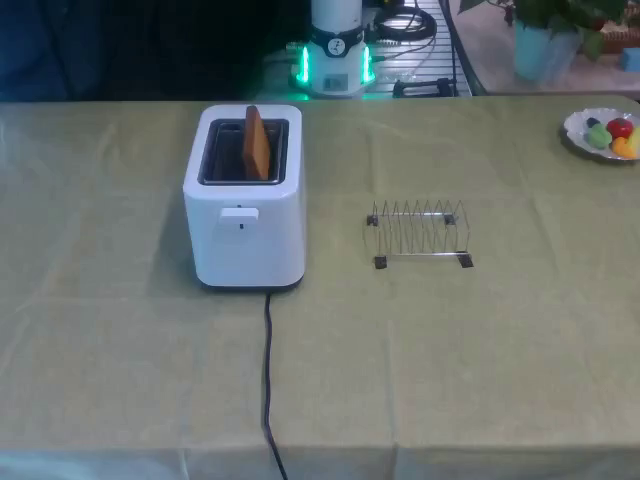}}\hfill
	\taskpanel{(4) Wipe board}{Surface coverage and contact-rich wiping}
	{\includegraphics[height=\aspaappendiximageheight,trim={80bp 0bp 80bp 0bp},clip]{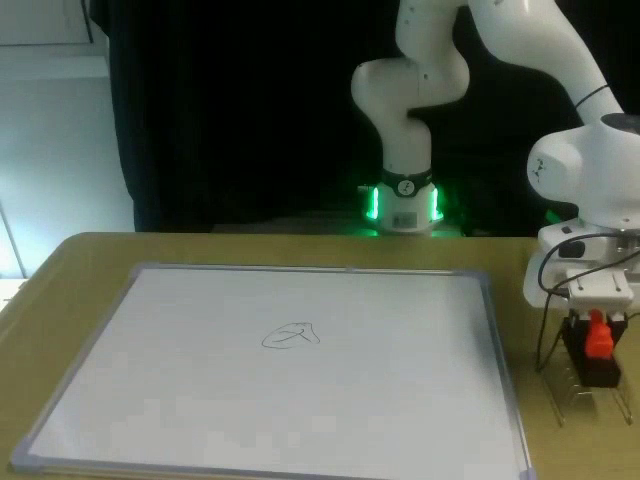}}
	{\includegraphics[height=\aspaappendiximageheight,trim={80bp 0bp 80bp 0bp},clip]{figures/real_world_frames/wipe_board/02_cam_high_frame_00092.png}}
	{\includegraphics[height=\aspaappendiximageheight,trim={80bp 0bp 80bp 0bp},clip]{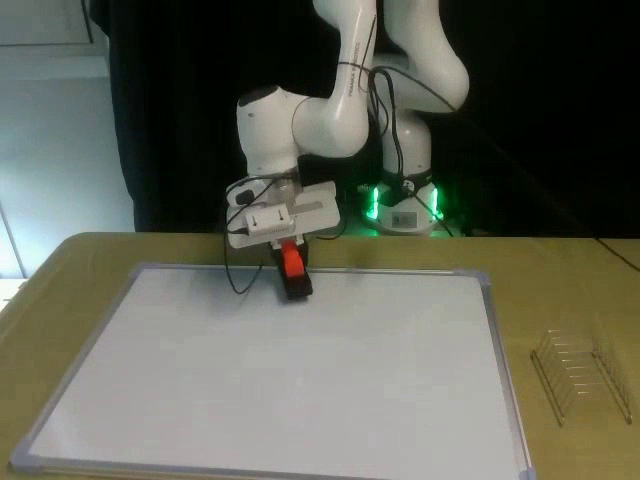}}\par
	\caption{Real-world platforms and tasks. White outlines on the left mark the robot arms and visible cameras. The Franka overhead camera is outside the frame. Each task panel shows three overhead frames in chronological order from a single demonstration. Figures~\ref{fig:app_piper_rollout_cases} and~\ref{fig:app_franka_rollout_cases} show successful and failed evaluation trials.}
	\label{fig:real_world_robot_platforms}
\end{figure*}

\subsection{Architecture and Optimization}
\label{app:resolved_configs}
The auxiliary IDMs use the architecture in Table~\ref{tab:idm_architecture}.
We train the entire network with AdamW using $(\beta_1,\beta_2)=(0.9,0.95)$ and a weight decay of $10^{-2}$. We warm up the shared learning rate linearly to $10^{-4}$ over the first 5\% of updates, then use cosine decay to reach $10^{-6}$. 

\begin{table}[htbp]
    \centering
    \caption{\textbf{Auxiliary IDM architecture.}}
    \label{tab:idm_architecture}
    \footnotesize
    \begin{tabular}{ll}
        \toprule
        Setting & Value \\
        \midrule
        Video layer $\ell_k$ & 8, 16, 24, 30 \\
        DCT coefficients $R_k$ & 8, 12, 16, 24 \\
        \midrule
        Transformer blocks / width & 2 / 1,024 \\
        Attention heads / head width & 16 / 64 \\
        Normalization & RMSNorm \\
        Q/K normalization & RMSNorm \\
        FFN activation & SwiGLU \\
        FFN ratio / gated width & 4.0 / 2,730 \\
        Attention / projection dropout & 0 / 0 \\
        \bottomrule
    \end{tabular}
\end{table}

\begin{table}[t]
    \centering
    \caption{\textbf{Auxiliary IDM depth.} LIBERO success rates (\%) for different numbers of Transformer blocks per IDM.}
    \label{tab:idm_depth_ablation}
    \footnotesize
    \setlength{\tabcolsep}{3pt}
    \begin{tabular*}{\columnwidth}{@{\extracolsep{\fill}}cccccc@{}}
        \toprule
        Blocks & Spatial & Object & Goal & Long & Avg. \\
        \midrule
        1 & 98.8 & 99.4 & \textbf{99.4} & 97.0 & 98.7 \\
        2 & \textbf{99.2} & 99.2 & 99.2 & 97.6 & 98.8 \\
        5 & 99.0 & \textbf{100.0} & 98.8 & \textbf{98.0} & \textbf{99.0} \\
        \bottomrule
    \end{tabular*}
\end{table}

\begin{table}[t]
    \centering
    \caption{\textbf{Auxiliary IDM count.} LIBERO success rates (\%) for each set of supervised video layers.}
    \label{tab:idm_count_ablation}
    \footnotesize
    \setlength{\tabcolsep}{3pt}
    \begin{tabular*}{\columnwidth}{@{\extracolsep{\fill}}ccccccc@{}}
        \toprule
        IDMs & Layers & Spatial & Object & Goal & Long & Avg. \\
        \midrule
        0 & -- & \textbf{99.2} & \textbf{100.0} & 98.6 & 96.2 & 98.5 \\
        2 & 15, 30 & 98.8 & 99.6 & 98.6 & \textbf{97.8} & 98.7 \\
        4 & 8, 16, 24, 30 & \textbf{99.2} & 99.2 & \textbf{99.2} & 97.6 & \textbf{98.8} \\
        \bottomrule
    \end{tabular*}
\end{table}

\begin{table}[t]
    \centering
    \caption{\textbf{Effect of DCT truncation order.} Success rates (\%) on LIBERO.}
    \label{tab:dct_truncation_order}
    \footnotesize
    \setlength{\tabcolsep}{3pt}
    \begin{tabular*}{\columnwidth}{@{\extracolsep{\fill}}lccccc@{}}
        \toprule
        DCT schedule & Spatial & Object & Goal & Long & Avg. \\
        \midrule
        Coarse to fine & \textbf{99.20} & 99.20 & \textbf{99.20} & \textbf{97.60} & \textbf{98.80} \\
        Reversed & 98.20 & \textbf{99.40} & \textbf{99.20} & 96.00 & 98.20 \\
        \bottomrule
    \end{tabular*}
\end{table}

\subsection{Evaluation Details}
\label{app:policy_execution}
\paragraph{Inference and replanning.}
In evaluation, AsPa predicts a 32-step chunk using 2 video and 10 action flow denoising steps. We use sequential inference on RoboTwin and asynchronous joint inference elsewhere. The controller replans after the first 10 actions on LIBERO or the first 24 on RoboTwin, RoboCasa, and the real-world tasks. Section~\ref{app:inference_efficiency} compares the latency of these schedules.

\paragraph{Visual prediction metrics.}
For the LIBERO visual prediction evaluation in Sec.~5.4, we execute all $H$ actions in each predicted chunk. For a chunk starting at step $t$ of episode $e$, we can then compare the final predicted frame $\hat{\mathbf{v}}_{t+H\mid t}^{(e)}$ with the simulator frame $\mathbf{v}_{t+H}^{(e)}$ at the same time point.
Let $\mathcal{P}_H$ contain the pairs $(e,t)$ for all complete chunks in successful rollouts, including chunks from intermediate planning cycles.
We compute each metric $m$ (RGB MSE, LPIPS~\cite{zhang2018unreasonable}, SSIM, or PSNR) for each pair of main-camera frames and report the mean over pairs:
\begin{equation}
    \bar{m} = \frac{1}{\lvert\mathcal{P}_H\rvert}
       \sum_{(e,t)\in\mathcal{P}_H}
       m\!\left(\hat{\mathbf{v}}_{t+H\mid t}^{(e)}, \mathbf{v}_{t+H}^{(e)}\right).
    \label{eq:app_visual_prediction_metrics}
\end{equation}

\subsection{Real-World Platforms and Evaluation Protocol}
\label{app:real_world_evaluation}
Figure~\ref{fig:real_world_robot_platforms} shows both camera setups and demonstrations of all four tasks. On each robot, an overhead camera captures the workspace and a camera on each wrist records close-up views of gripper--object interactions.
We evaluate AsPa, DreamZero, and Fast-WAM in 20 trials per task, varying the lighting and initial states. We report $\mathrm{SR}=(N_{\mathrm{success}}/20)\times100\%$, where $N_{\mathrm{success}}$ is the number of successful trials. Timeouts count as failures. Section~\ref{app:real_world_rollout_cases} illustrates the case study for real-world experiments.

\newsavebox{\aspaDctPlot}
\begin{lrbox}{\aspaDctPlot}
\begin{minipage}{\textwidth}
    \centering
    \captionsetup{type=figure}
    \setlength{\unitlength}{\dimexpr\linewidth/878\relax}
    \newcommand{\dctplotrow}[4]{%
        \put(0,#1){\includegraphics[width=\linewidth,trim={0bp #1bp 0bp #2bp},clip]{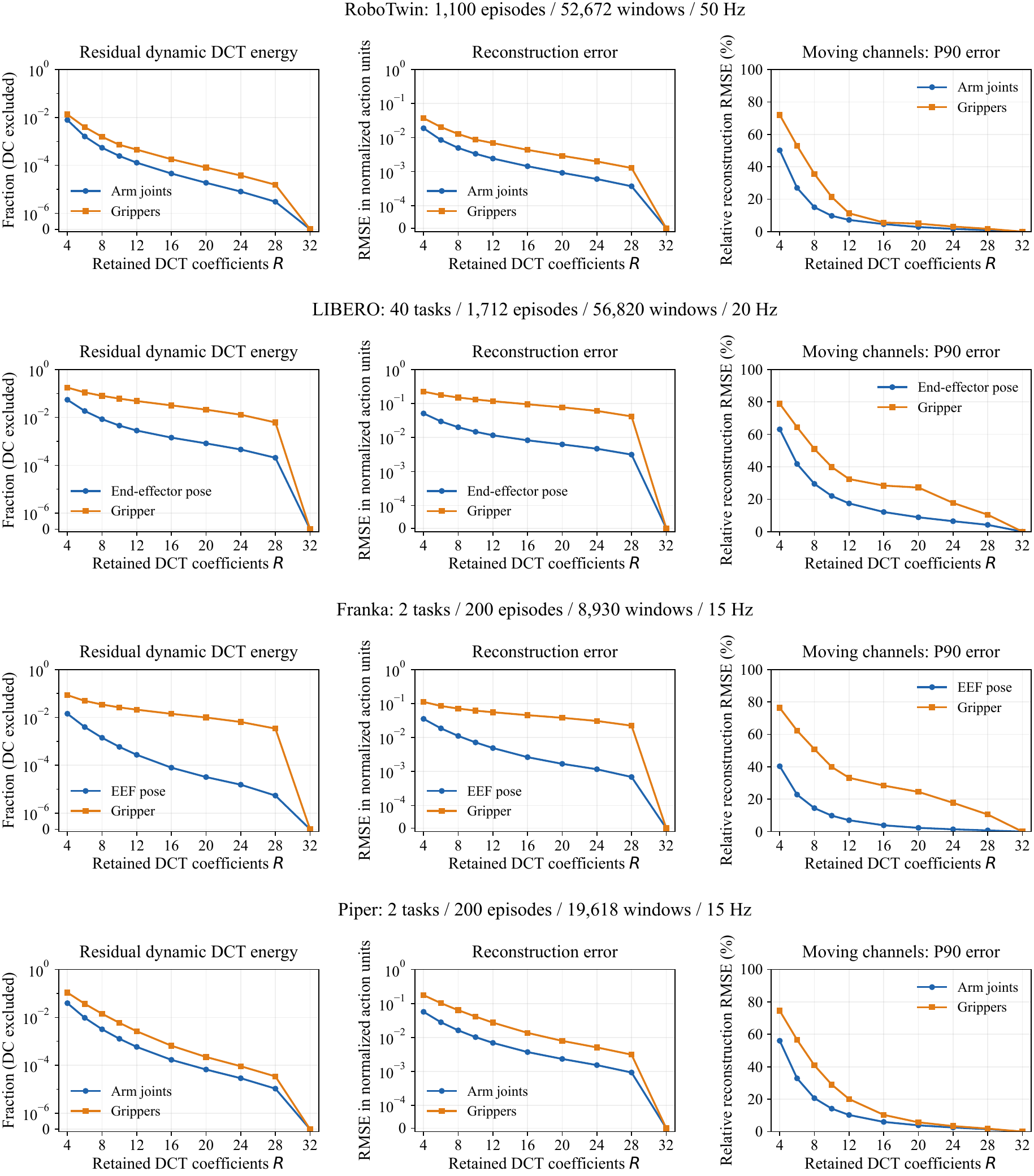}}%
        \put(0,#3){\makebox(0,0)[l]{\small\bfseries #4}}%
    }
    \begin{picture}(878,999)
        \dctplotrow{754}{22}{989}{(a) RoboTwin / 50\,Hz}
        \dctplotrow{499}{277}{734}{(b) LIBERO / 20\,Hz}
        \dctplotrow{244}{532}{479}{(c) Franka / 15\,Hz}
        \dctplotrow{0}{787}{224}{(d) Piper / 15\,Hz}
    \end{picture}
    \caption{DCT truncation on recorded action trajectories. The rows show RoboTwin, LIBERO, Franka, and Piper from top to bottom. The left column shows the fraction of pooled dynamic energy in the omitted modes, with the DC term excluded from the total. The middle column shows reconstruction RMSE in normalized action units. The right column shows the 90th percentile of relative RMSE (RMSE divided by dynamic RMS) over channel--window pairs with dynamic RMS above 0.01. The coefficient count $R$ includes the DC term.}
    \label{fig:robotwin_dct_analysis}
\end{minipage}
\end{lrbox}

\section{Supplementary Experiments}
\label{app:extended_ablations}
\subsection{Auxiliary IDM Depth}
\label{app:idm_depth_ablation}
Table~\ref{tab:idm_depth_ablation} compares IDMs with one, two, or five Transformer blocks on LIBERO. Two blocks reach a mean success rate of 98.8\%, close to the 99.0\% achieved with five. We therefore use two blocks to balance training cost and performance.

\begin{figure*}[t]
    \centering
    \newcommand{\aspaattentionrow}[2]{%
        \textbf{\small #1}\\
        #2\\%
    }
    \begin{tabular}{@{}l@{}}
        \aspaattentionrow{(a) Retrieving a bowl from the top drawer}{\includegraphics[width=\linewidth]{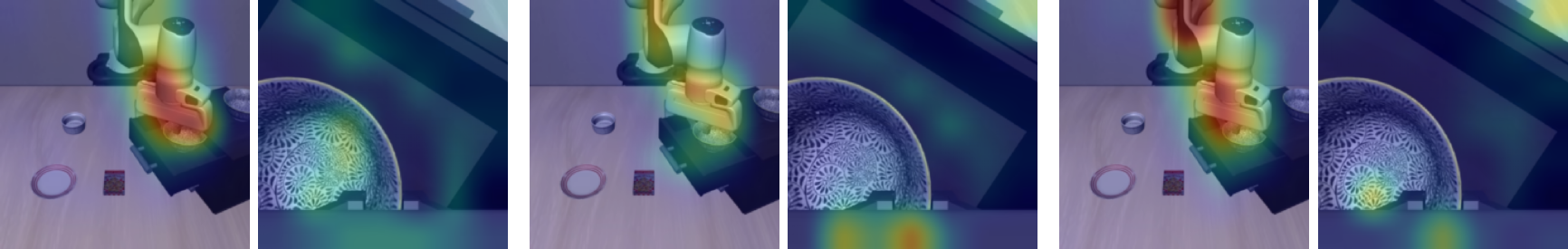}}
        \addlinespace[4pt]
        \aspaattentionrow{(b) Placing a wine bottle on the rack}{\includegraphics[width=\linewidth]{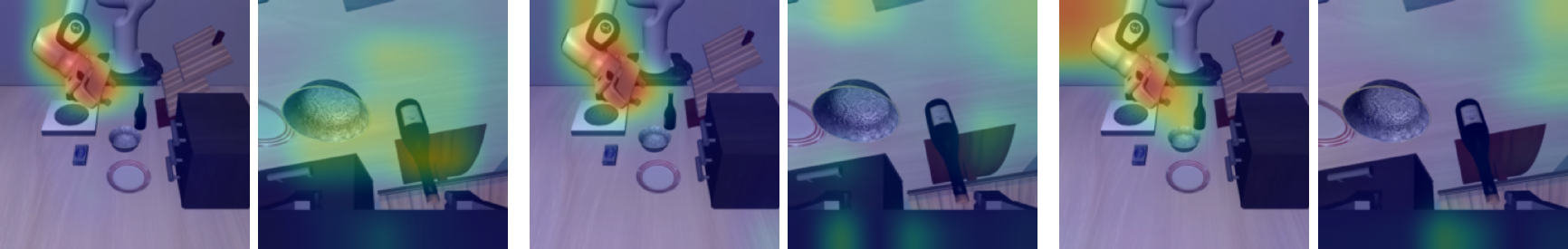}}
        \addlinespace[4pt]
        \aspaattentionrow{(c) Turning on the stove and placing the moka pot}{\includegraphics[width=\linewidth]{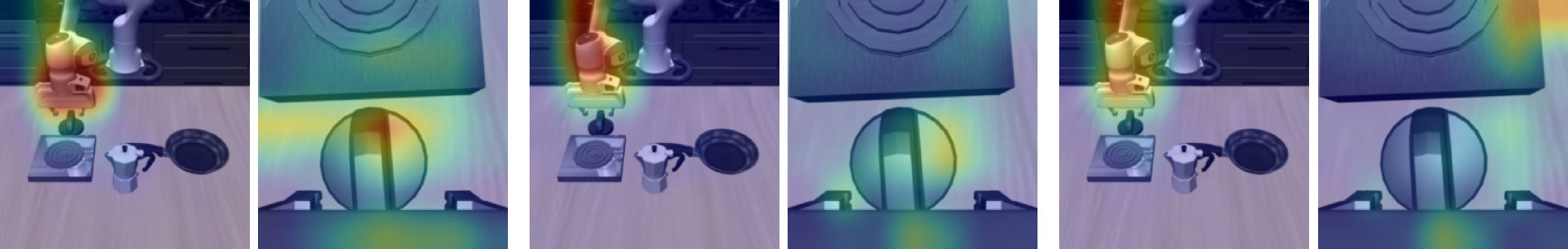}}
    \end{tabular}
    \caption{\textbf{Auxiliary IDM cross-attention on LIBERO.} The three pairs correspond to layers 8, 16, and 24 from left to right. Each pair shows the main and wrist views in that order.}
    \label{fig:app_additional_libero_idm_attention}
\end{figure*}

\subsection{Number of Auxiliary IDMs}
\label{app:idm_count_ablation}
We vary the number of auxiliary IDMs with action structuring enabled. We selected the supervised layers empirically, finding that performance varied little with their exact positions as long as the IDMs were distributed across the depth of the video backbone. Mean LIBERO success rises from 98.5\% without IDMs to 98.7\% with two and 98.8\% with four (Table~\ref{tab:idm_count_ablation}).

\subsection{DCT Truncation Order}
\label{app:dct_truncation_order}
To test whether the order of supervision matters, we assign the same DCT coefficient budgets to the auxiliary IDMs in two orders. The coarse-to-fine schedule increases the budget with depth, and the reversed schedule decreases it. Relative to the reversed schedule, coarse-to-fine supervision improves mean LIBERO success by 0.60 percentage points, with the largest gain on the Long suite (1.60 points, Table~\ref{tab:dct_truncation_order}). These results favor adding higher-frequency targets at greater depths.

\begin{table}[t]
    \centering
    \caption{\textbf{Action planning latency.} Vid. F.S. and Act. F.S. denote the numbers of video and action flow steps, respectively. We report mean latency $\pm$ standard deviation in milliseconds, measured on the same hardware.}
    \label{tab:inference_optimization_latency}
    \footnotesize
    \setlength{\tabcolsep}{2pt}
    \begin{tabular}{@{}lcccc@{}}
        \toprule
        Mode & Vid. F.S. & Act. F.S. & Original (ms) & Optimized (ms) \\
        \midrule
        Sequential & 10 & 10 & $571.63\pm5.74$ & $410.22\pm0.56$ \\
        Sequential & 2 & 10 & $318.93\pm1.91$ & $183.52\pm0.14$ \\
        Synchronous & 10 & 10 & $474.10\pm1.01$ & $358.96\pm0.65$ \\
        Asynchronous & 2 & 10 & $\boldsymbol{302.61\pm11.90}$ & $\boldsymbol{142.56\pm0.55}$ \\
        \bottomrule
    \end{tabular}
\end{table}

\subsection{Inference Schedules and Runtime}
\label{app:inference_efficiency}
The three inference schedules differ in when they update the video and action streams. Sequential inference denoises the video before the actions. Synchronous joint inference updates both streams at every step, while asynchronous joint inference lets each stream follow its own schedule.
We compare latency on LIBERO using an NVIDIA GeForce RTX 5090 GPU after removing the auxiliary IDMs. For the optimized runs, we precompute instruction embeddings and compile the denoising blocks with \texttt{torch.compile}. The asynchronous implementation also uses separate CUDA streams and replays CUDA graphs for fixed tensor shapes. All timings measure steady-state latency after model loading and compilation.
Table~\ref{tab:inference_optimization_latency} shows that reducing the number of video denoising steps from 10 to 2 cuts the latency of optimized sequential inference by more than half when the action schedule is fixed. With the same 2 video and 10 action steps, the optimized asynchronous implementation reduces latency per action chunk by a further 22\%. We use asynchronous inference on LIBERO and sequential inference on RoboTwin, where sequential inference yields better control performance.

\subsection{Detailed LIBERO-Plus Results}
\label{app:libero_plus_results}
LIBERO-Plus~\cite{fei2026liberoplus} contains 10,030 variants of 40 LIBERO tasks. Each variant preserves the task goal and changes the camera viewpoint, robot starting pose, instruction wording, lighting, background texture, sensor noise, or object layout. We evaluate AsPa once per variant.

AsPa has the highest overall success rate in Table~\ref{tab:libero_plus} at 73.2\%. Across perturbation types, its highest success rate occurs under lighting changes.

\begin{table}[t]
    \centering
    \caption{\textbf{LIBERO-Plus results by perturbation type.} Values are success rates in percent. We evaluate DreamZero, Cosmos Policy, and AsPa.}
    \label{tab:libero_plus}
    \footnotesize
    \setlength{\tabcolsep}{2.5pt}
    \begin{tabular*}{\columnwidth}{@{\extracolsep{\fill}}lccccc@{}}
        \toprule
        Method & Type & Camera & Robot & Language & Light \\
        \midrule
        $\pi_0$~\cite{black2024pi_0} & VLA & 13.8 & 6.0 & 58.8 & 85.0 \\
        OpenVLA-OFT~\cite{kim2025fine} & VLA & 56.4 & 31.9 & 79.5 & 88.7 \\
        Fast-WAM~\cite{yuan2026fast} & WAM & 16.4 & 44.5 & 68.9 & 78.2 \\
        OpenWAM-$\alpha$~\cite{wang2026openwam} & WAM & 33.8 & \textbf{76.1} & 88.0 & 97.0 \\
        DreamZero~\cite{ye2026world} & WAM & 47.3 & 46.0 & 79.8 & 86.2 \\
        Cosmos Policy~\cite{kim2026cosmos} & WAM & \textbf{74.8} & 43.5 & 10.5 & \textbf{97.8} \\
        \textbf{AsPa} & WAM & 56.7 & 58.0 & \textbf{92.7} & 93.4 \\
        \bottomrule
    \end{tabular*}
    \par\smallskip
    \begin{tabular*}{\columnwidth}{@{\extracolsep{\fill}}lcccc@{}}
        \toprule
        Method & Background & Noise & Layout & Overall \\
        \midrule
        $\pi_0$ & 81.4 & 79.0 & 68.9 & 53.6 \\
        OpenVLA-OFT & \textbf{93.3} & 75.8 & 74.2 & 69.6 \\
        Fast-WAM & 53.7 & 37.7 & 60.7 & 51.5 \\
        OpenWAM-$\alpha$ & 87.1 & 39.8 & 77.5 & 69.2 \\
        DreamZero & 63.0 & 71.4 & 75.7 & 66.3 \\
        Cosmos Policy & 90.0 & \textbf{93.0} & \textbf{82.5} & 68.4 \\
        \textbf{AsPa} & 62.3 & 70.2 & 82.1 & \textbf{73.2} \\
        \bottomrule
    \end{tabular*}
\end{table}

\subsection{RoboTwin Task-Level Results}
\label{app:robotwin_task_results}
We evaluate all 50 RoboTwin tasks with unseen instructions, running 100 trials per task in each condition. Among the methods in Table~\ref{tab:robotwin_task_results}, AsPa has the highest mean success rate under both Clean and Randomized conditions.
Action structuring alone yields its largest gain on Open Microwave under both conditions. On Turn Switch, action structuring raises the success rate, and adding hierarchical predictive alignment raises it further. 
\begin{table*}[p]
    \centering
    \caption{\textbf{RoboTwin 2.0 results for baselines and AsPa variants.} Each column pair gives the percentage of successful trials under Clean and Randomized conditions. For AsPa variants, $\checkmark$ denotes an enabled component and $\times$ a disabled one. AS denotes action structuring, and HPA denotes hierarchical predictive alignment. Bold marks the highest rate for each task and condition, including ties. }
    \label{tab:robotwin_task_results}
    \footnotesize
    \setlength{\tabcolsep}{2.5pt}
    \begin{tabularx}{\linewidth}{@{}l*{12}{>{\centering\arraybackslash}X}}
        \toprule
        \multirow{3}{*}{Task} & \multicolumn{6}{c}{Baselines} & \multicolumn{6}{c}{AsPa variants} \\
        \cmidrule(lr){2-7}\cmidrule(lr){8-13}
        & \multicolumn{2}{c}{Fast-WAM~\cite{yuan2026fast}}
        & \multicolumn{2}{c}{LingBot-VA~\cite{lingbot-va2026}}
        & \multicolumn{2}{c}{OpenWAM-$\alpha$~\cite{roboseed2026}}
        & \multicolumn{2}{c}{AS~$\times$, HPA~$\times$}
        & \multicolumn{2}{c}{AS~$\checkmark$, HPA~$\times$}
        & \multicolumn{2}{c}{AS~$\checkmark$, HPA~$\checkmark$} \\
        \cmidrule(lr){2-3}\cmidrule(lr){4-5}\cmidrule(lr){6-7}\cmidrule(lr){8-9}\cmidrule(lr){10-11}\cmidrule(lr){12-13}
        & Clean & Rand. & Clean & Rand. & Clean & Rand. & Clean & Rand. & Clean & Rand. & Clean & Rand. \\
        \midrule
        Adjust Bottle & \textbf{100} & \textbf{100} & 90 & 94 & \textbf{100} & 99 & \textbf{100} & \textbf{100} & \textbf{100} & \textbf{100} & 99 & \textbf{100} \\
        Beat Block Hammer & \textbf{99} & 97 & 96 & 98 & 98 & \textbf{99} & 96 & 95 & \textbf{99} & 97 & \textbf{99} & \textbf{99} \\
        Blocks Ranking RGB & \textbf{100} & \textbf{100} & 99 & 98 & \textbf{100} & 96 & \textbf{100} & 98 & \textbf{100} & 98 & \textbf{100} & 99 \\
        Blocks Ranking Size & \textbf{94} & \textbf{98} & \textbf{94} & 96 & 78 & 77 & 90 & 89 & 77 & 93 & 80 & 81 \\
        Click Alarm Clock & \textbf{100} & \textbf{100} & 99 & \textbf{100} & 97 & \textbf{100} & \textbf{100} & \textbf{100} & \textbf{100} & \textbf{100} & \textbf{100} & \textbf{100} \\
        Click Bell & \textbf{100} & \textbf{100} & \textbf{100} & \textbf{100} & \textbf{100} & \textbf{100} & \textbf{100} & \textbf{100} & \textbf{100} & \textbf{100} & \textbf{100} & \textbf{100} \\
        Dump Bin Big Bin & 97 & 96 & 89 & 96 & 97 & 97 & \textbf{99} & \textbf{99} & 97 & \textbf{99} & 97 & 98 \\
        Grab Roller & \textbf{100} & \textbf{100} & \textbf{100} & \textbf{100} & \textbf{100} & 99 & \textbf{100} & \textbf{100} & \textbf{100} & \textbf{100} & \textbf{100} & \textbf{100} \\
        Handover Block & 95 & 81 & \textbf{99} & 78 & 96 & \textbf{97} & 88 & 66 & 96 & 93 & \textbf{99} & 96 \\
        Handover Mic & 99 & \textbf{100} & 94 & 96 & 89 & 95 & \textbf{100} & \textbf{100} & 98 & \textbf{100} & \textbf{100} & \textbf{100} \\
        \addlinespace[2pt]
        Hanging Mug & 58 & 62 & 40 & 28 & 43 & 54 & 66 & \textbf{66} & 39 & 45 & \textbf{67} & 63 \\
        Lift Pot & \textbf{100} & \textbf{100} & \textbf{100} & 99 & \textbf{100} & \textbf{100} & \textbf{100} & 99 & \textbf{100} & \textbf{100} & \textbf{100} & 99 \\
        Move Can Pot & 90 & 88 & 94 & 97 & \textbf{99} & 99 & 86 & 85 & \textbf{99} & \textbf{100} & \textbf{99} & 98 \\
        Move Pill Bottle Pad & \textbf{100} & 99 & 99 & 99 & 99 & 99 & \textbf{100} & \textbf{100} & \textbf{100} & \textbf{100} & 99 & \textbf{100} \\
        Move Playing Card Away & \textbf{100} & \textbf{100} & \textbf{100} & 99 & \textbf{100} & \textbf{100} & \textbf{100} & \textbf{100} & \textbf{100} & \textbf{100} & \textbf{100} & \textbf{100} \\
        Move Stapler Pad & 77 & 64 & 91 & 79 & \textbf{98} & \textbf{98} & 70 & 58 & 96 & 93 & 94 & 95 \\
        Open Laptop & 98 & \textbf{100} & 92 & 94 & \textbf{99} & 99 & \textbf{99} & 99 & 95 & \textbf{100} & 95 & \textbf{100} \\
        Open Microwave & 62 & 45 & 82 & 86 & \textbf{96} & 73 & 23 & 26 & 94 & 92 & 92 & \textbf{93} \\
        Pick Diverse Bottles & 80 & 85 & \textbf{89} & 82 & 83 & 84 & \textbf{89} & 81 & 83 & 87 & 87 & \textbf{94} \\
        Pick Dual Bottles & \textbf{100} & 96 & \textbf{100} & 99 & 95 & 98 & 93 & 91 & 97 & 95 & \textbf{100} & \textbf{100} \\
        \addlinespace[2pt]
        Place A2B Left & 95 & 93 & 97 & 93 & 97 & \textbf{98} & 99 & \textbf{98} & \textbf{100} & 97 & 98 & \textbf{98} \\
        Place A2B Right & 93 & \textbf{99} & 97 & 95 & \textbf{100} & 96 & 96 & 95 & 98 & 96 & \textbf{100} & 95 \\
        Place Bread Basket & 91 & 93 & \textbf{97} & 95 & 94 & 97 & \textbf{97} & 95 & 92 & 94 & 94 & \textbf{98} \\
        Place Bread Skillet & 90 & 93 & \textbf{95} & 90 & 90 & 88 & 92 & 91 & 91 & \textbf{94} & 94 & 87 \\
        Place Burger Fries & 96 & \textbf{99} & 97 & 95 & 97 & \textbf{99} & \textbf{100} & 95 & 95 & 97 & 96 & 96 \\
        Place Can Basket & 71 & 69 & \textbf{81} & \textbf{84} & 78 & 76 & 74 & 76 & 62 & 47 & 60 & 63 \\
        Place Cans Plastic Box & 99 & 96 & \textbf{100} & 99 & 99 & \textbf{100} & 99 & 98 & \textbf{100} & 96 & 99 & 99 \\
        Place Container Plate & 96 & \textbf{100} & 99 & 97 & \textbf{100} & 97 & 98 & \textbf{100} & 98 & 98 & 97 & 97 \\
        Place Dual Shoes & 94 & 88 & 94 & 89 & 96 & \textbf{91} & 83 & 90 & 91 & 88 & \textbf{99} & 90 \\
        Place Empty Cup & \textbf{100} & \textbf{100} & \textbf{100} & \textbf{100} & \textbf{100} & \textbf{100} & 99 & 99 & \textbf{100} & \textbf{100} & \textbf{100} & 99 \\
        \addlinespace[2pt]
        Place Fan & 96 & 96 & \textbf{99} & 93 & 97 & 95 & 93 & 93 & 98 & \textbf{98} & 98 & 95 \\
        Place Mouse Pad & 83 & 89 & 93 & 96 & \textbf{99} & \textbf{99} & 89 & 86 & 98 & 93 & 96 & 92 \\
        Place Object Basket & 89 & 88 & 91 & 88 & \textbf{93} & \textbf{89} & 81 & 73 & 80 & 79 & 84 & 79 \\
        Place Object Scale & 90 & 97 & 96 & 95 & 95 & \textbf{99} & 95 & 94 & \textbf{100} & 97 & 96 & 95 \\
        Place Object Stand & 90 & 94 & \textbf{99} & 96 & 97 & 97 & 95 & 96 & \textbf{99} & 92 & \textbf{99} & \textbf{99} \\
        Place Phone Stand & 97 & 99 & 97 & 97 & 93 & 95 & 93 & 96 & \textbf{99} & \textbf{100} & \textbf{99} & 94 \\
        Place Shoe & 96 & 99 & 98 & 98 & \textbf{100} & \textbf{100} & 94 & 93 & 96 & 95 & 96 & 95 \\
        Press Stapler & \textbf{90} & \textbf{97} & 85 & 82 & \textbf{90} & 94 & 85 & 93 & 79 & 63 & 84 & 90 \\
        Put Bottles Dustbin & 95 & 90 & 87 & 91 & 94 & \textbf{95} & 83 & 85 & 96 & 94 & \textbf{98} & 93 \\
        Put Object Cabinet & 94 & 89 & 85 & 87 & 88 & 92 & 86 & 85 & \textbf{96} & 89 & 95 & \textbf{94} \\
        \addlinespace[2pt]
        Rotate QR Code & 93 & 89 & \textbf{96} & 91 & 93 & \textbf{96} & 86 & 90 & 88 & 83 & 92 & 90 \\
        Scan Object & 89 & 92 & 96 & 91 & \textbf{97} & 94 & 91 & 92 & 89 & 93 & 90 & \textbf{95} \\
        Shake Bottle & \textbf{100} & \textbf{100} & \textbf{100} & 97 & \textbf{100} & \textbf{100} & \textbf{100} & \textbf{100} & \textbf{100} & \textbf{100} & \textbf{100} & 98 \\
        Shake Bottle Horizontally & \textbf{100} & \textbf{100} & \textbf{100} & 99 & \textbf{100} & \textbf{100} & \textbf{100} & \textbf{100} & \textbf{100} & \textbf{100} & \textbf{100} & 98 \\
        Stack Blocks Three & 95 & 97 & \textbf{99} & \textbf{98} & 97 & 96 & 98 & 97 & 98 & \textbf{98} & 96 & \textbf{98} \\
        Stack Blocks Two & \textbf{100} & \textbf{100} & \textbf{100} & 98 & \textbf{100} & \textbf{100} & \textbf{100} & \textbf{100} & \textbf{100} & \textbf{100} & \textbf{100} & 99 \\
        Stack Bowls Three & 80 & 81 & 86 & 83 & 85 & 80 & 84 & 84 & \textbf{91} & 79 & 89 & \textbf{91} \\
        Stack Bowls Two & 92 & \textbf{98} & 94 & \textbf{98} & \textbf{97} & 94 & 96 & 96 & 95 & 92 & 95 & 97 \\
        Stamp Seal & 90 & 94 & 96 & 97 & 96 & 98 & 92 & 91 & \textbf{99} & \textbf{99} & 93 & 91 \\
        Turn Switch & 61 & 59 & 44 & 45 & 72 & 65 & 63 & 65 & 67 & 73 & \textbf{74} & \textbf{79} \\
        \midrule
        \textbf{Condition mean} & 91.88 & 91.78 & 92.93 & 91.55 & 94.02 & 93.66 & 90.80 & 89.96 & 93.30 & 92.32 & \textbf{94.36} & \textbf{93.98} \\
        \textbf{Overall mean} & \multicolumn{2}{c}{91.83} & \multicolumn{2}{c}{92.24} & \multicolumn{2}{c}{93.84} & \multicolumn{2}{c}{90.38} & \multicolumn{2}{c}{92.81} & \multicolumn{2}{c}{\textbf{94.17}} \\
        \bottomrule
    \end{tabularx}
\end{table*}

\raggedbottom
\section{Trajectory and Attention Analysis}
\label{app:diagnostics}
\subsection{Empirical Choice of DCT Coefficient Budgets}
\label{app:dct_analysis}
To choose the DCT budgets, we reconstruct each recorded action channel from its first $R$ coefficients using Eq.~\eqref{eq:app_inverse_dct}. We use complete 32-step windows. Because the DCT basis is orthonormal, the energy in the omitted modes equals the sum of squared reconstruction errors. In each of the four datasets, the first eight coefficients capture more than 99\% of the pooled dynamic energy in the arm channels. These channels encode joint angles on RoboTwin and Piper and EEF pose on LIBERO and Franka.

Figure~\ref{fig:robotwin_dct_analysis} shows that, for active gripper windows on LIBERO and Franka, the 90th percentile of relative RMSE falls from about 51\% at $R=8$ to 32--33\% at $R=12$, 28\% at $R=16$, and 18\% at $R=24$. We therefore start with eight coefficients to capture overall arm motion and increase the budget $R_k$ with depth to include the higher-frequency components of gripper transitions (Table~\ref{tab:idm_architecture}).

\subsection{Auxiliary IDM Cross-Attention on LIBERO}
\label{app:additional_libero_idm_attention}
Figure~\ref{fig:app_additional_libero_idm_attention} shows main- and wrist-view attention maps from the IDMs for three LIBERO tasks. Across the layers shown, attention patterns vary, but main-view attention generally peaks on or near the arm and gripper.

\subsection{NMI of Action-to-Visual Attention}
\label{app:action_patch_nmi}
For the LIBERO attention analysis in Sec.~5.8 of the main paper, we retrain AsPa and $\pi_{0.5}$, each with and without action structuring, using seven-step action chunks ($H=7$). Each action query represents one of the $D=7$ control channels under action structuring or one of the $H$ timesteps under standard tokenization. All four variants therefore have $N_a=7$ action queries per chunk.

Let $\alpha_{ij}$ denote the probability that action query $i$ assigns to visual key $j$ after softmax over the valid visual keys. We sample the query index $Q$ uniformly and the key index $V$ from that query's attention distribution. Their joint and marginal probabilities are
\begin{equation}
    \begin{aligned}
        &P(i,j) = \alpha_{ij}/N_a,\\
        &P_Q(i) = \sum_j P(i,j),\\
        &P_V(j) = \sum_i P(i,j).
    \end{aligned}
    \label{eq:app_attention_joint_distribution}
\end{equation}
Their mutual information is
\begin{equation}
    I(Q;V)=\sum_{i,j}P(i,j)\log\frac{P(i,j)}{P_Q(i)P_V(j)}.
    \label{eq:app_attention_mutual_information}
\end{equation}
Terms with zero joint probability contribute zero. With $\mathcal{H}(Q)=\log N_a$ and $\mathcal{H}(V)=-\sum_j P_V(j)\log P_V(j)$, the normalized mutual information~\cite{kvalseth2017normalized} is
\begin{equation}
    \operatorname{NMI}=\frac{2I(Q;V)}{\mathcal{H}(Q)+\mathcal{H}(V)}.
    \label{eq:app_attention_nmi}
\end{equation}
We compute NMI for each head at each denoising step, then average within planning cycles, across cycles, and finally across tasks with equal task weights. Each curve in Figure~\ref{fig:layerwise_nmi} of the main paper thus summarizes how attention varies across queries on the observations visited by that variant.

\section{Real-World Success and Failure Cases}
\label{app:real_world_rollout_cases}
On Piper, AsPa folds the towel in 6 of 20 attempts (30\%) and spreads jam on the toast in 8 of 20 (40\%). It succeeds more often than both baselines on each task. Figure~\ref{fig:app_piper_rollout_cases} shows one successful and one failed attempt at each task.

On Franka, AsPa puts the toast into the toaster in 18 of 20 attempts (90\%), the highest success rate among the three methods. It wipes the board clean in all 20 attempts (100\%), matching Fast-WAM. The failed wipe in Figure~\ref{fig:app_franka_rollout_cases} is from DreamZero.

\clearpage
\flushbottom

\begin{figure*}[p]
    \centering
    \usebox{\aspaDctPlot}
\end{figure*}

\begingroup
\setlength{\tabcolsep}{1.5pt}
\newcommand{\aspaoutcomelabelwidth}{76pt}
\newcommand{\aspaoutcomeframewidth}{\dimexpr(\textwidth-\aspaoutcomelabelwidth-15pt)/5\relax}
\newcommand{\aspaoutcomeframe}[1]{\raisebox{-.5\height}{#1}}
\newcommand{\aspaoutcomerow}[7]{%
    \parbox[c]{\aspaoutcomelabelwidth}{\raggedright\footnotesize\textbf{#1}\par #2} &
    \aspaoutcomeframe{#3} & \aspaoutcomeframe{#4} &
    \aspaoutcomeframe{#5} & \aspaoutcomeframe{#6} & \aspaoutcomeframe{#7}\\}

\begin{figure*}[p]
    \centering
    \begin{tabular}{@{}lccccc@{}}
        \aspaoutcomerow{Towel folding}{Success}
            {\includegraphics[width=\aspaoutcomeframewidth]{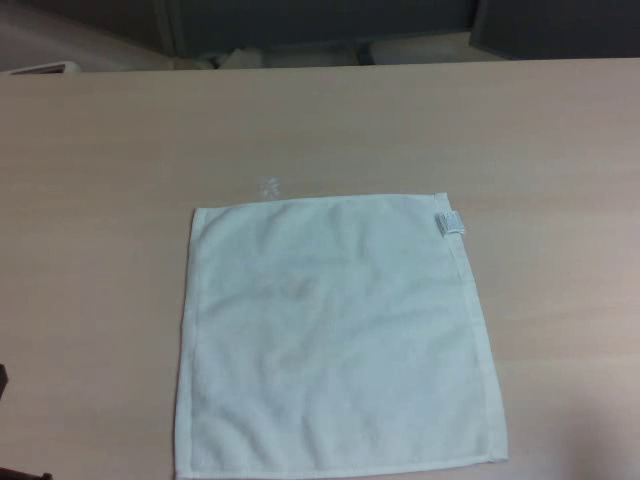}}
            {\includegraphics[width=\aspaoutcomeframewidth]{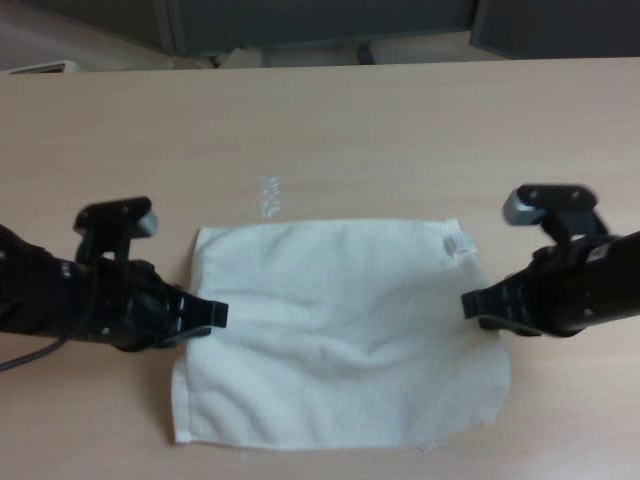}}
            {\includegraphics[width=\aspaoutcomeframewidth]{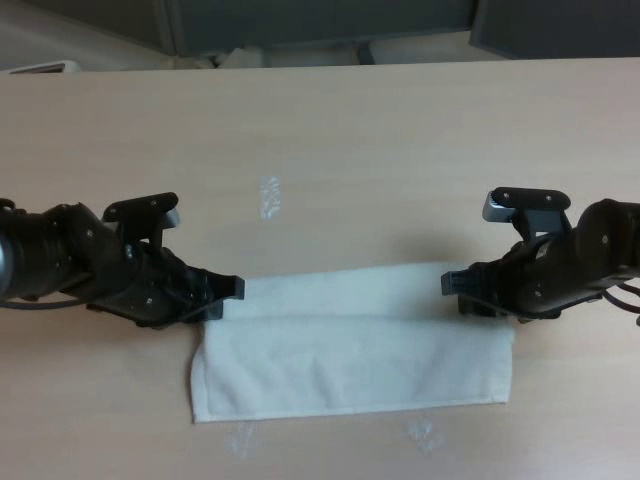}}
            {\includegraphics[width=\aspaoutcomeframewidth]{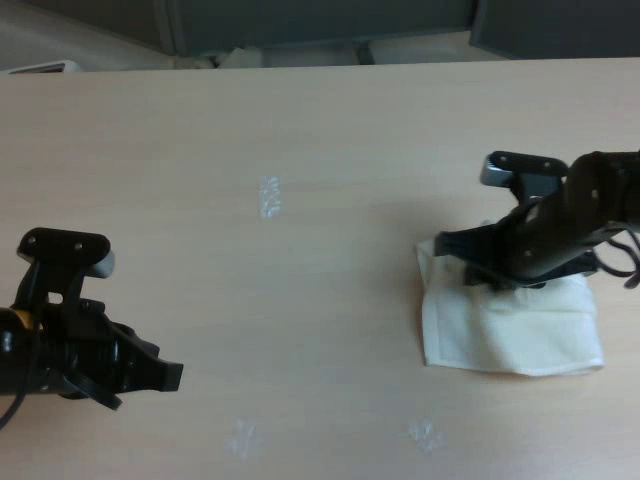}}
            {\includegraphics[width=\aspaoutcomeframewidth]{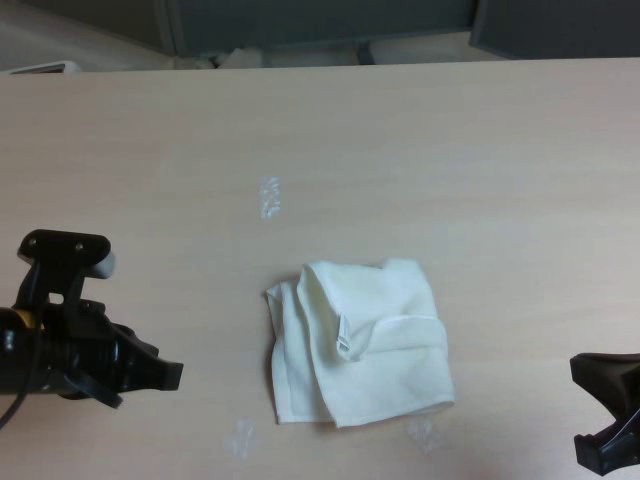}}
        \addlinespace[2pt]
        \aspaoutcomerow{Towel folding}{Failure}
            {\includegraphics[width=\aspaoutcomeframewidth]{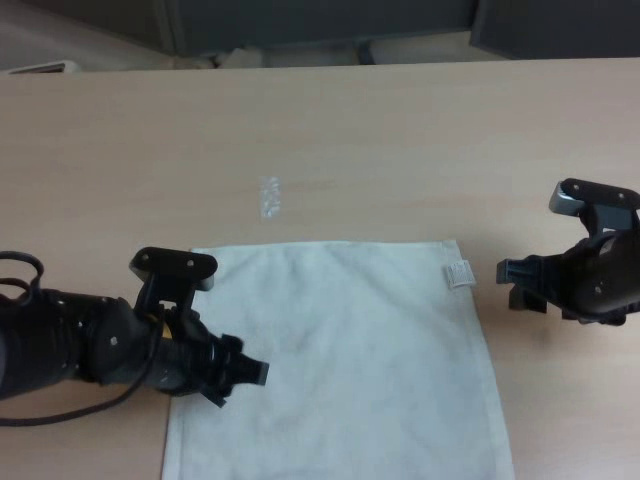}}
            {\includegraphics[width=\aspaoutcomeframewidth]{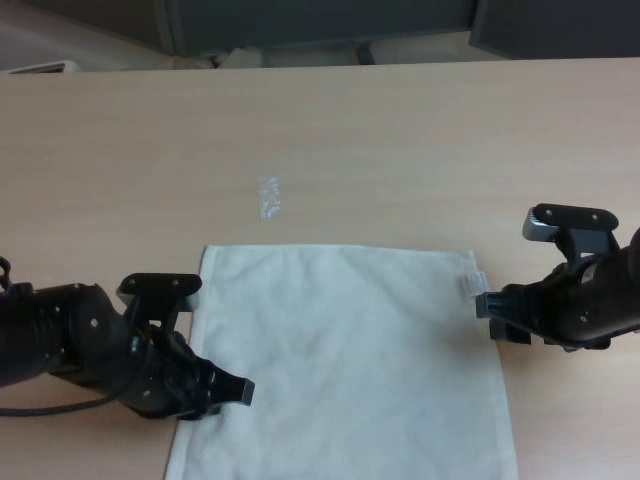}}
            {\includegraphics[width=\aspaoutcomeframewidth]{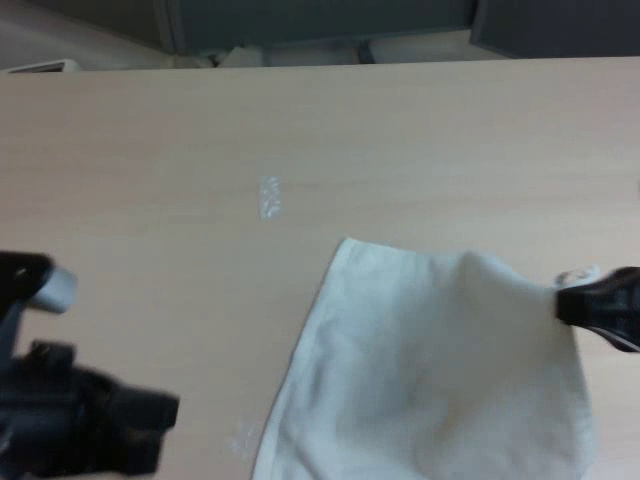}}
            {\includegraphics[width=\aspaoutcomeframewidth]{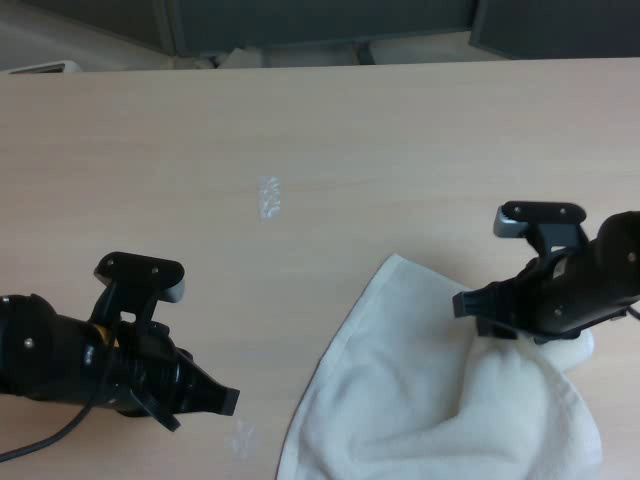}}
            {\includegraphics[width=\aspaoutcomeframewidth]{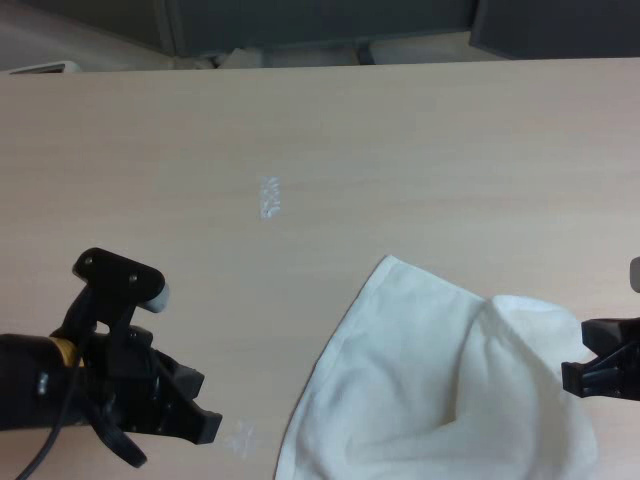}}
        \addlinespace[4pt]
        \aspaoutcomerow{Jam spreading}{Success}
            {\includegraphics[width=\aspaoutcomeframewidth]{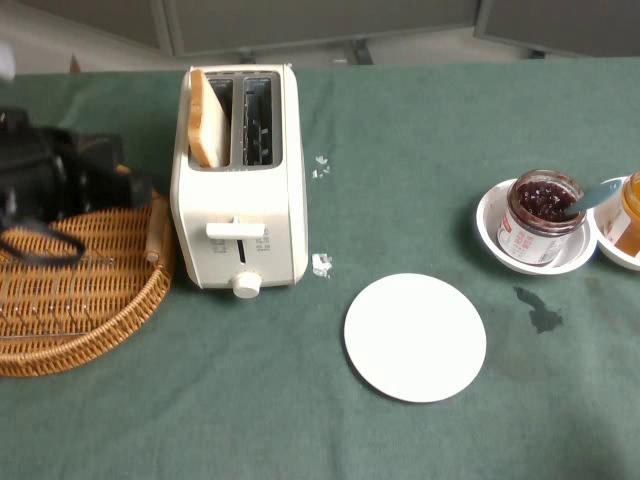}}
            {\includegraphics[width=\aspaoutcomeframewidth]{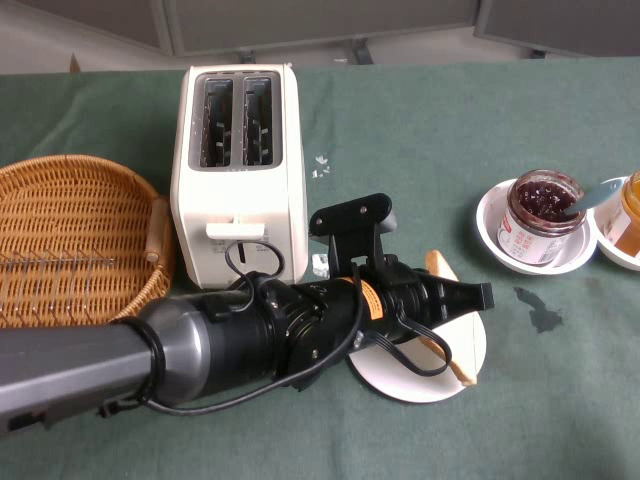}}
            {\includegraphics[width=\aspaoutcomeframewidth]{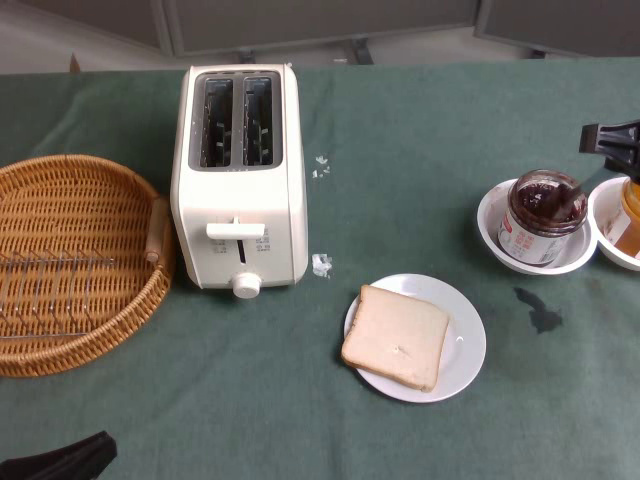}}
            {\includegraphics[width=\aspaoutcomeframewidth]{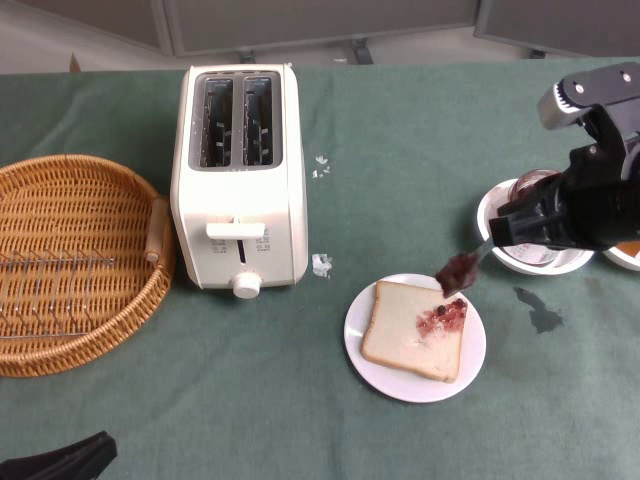}}
            {\includegraphics[width=\aspaoutcomeframewidth]{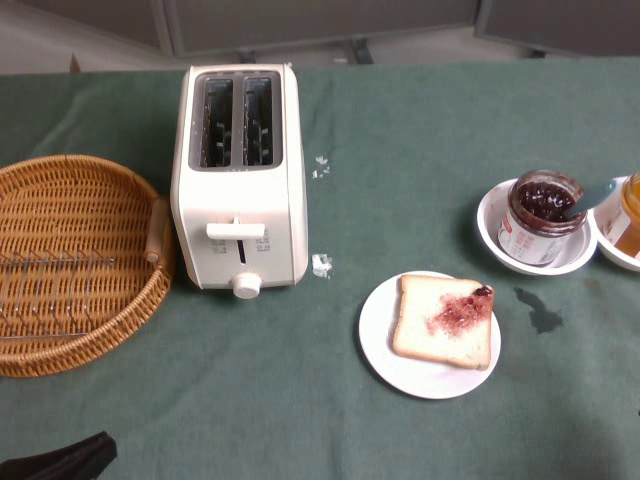}}
        \addlinespace[2pt]
        \aspaoutcomerow{Jam spreading}{Failure}
            {\includegraphics[width=\aspaoutcomeframewidth]{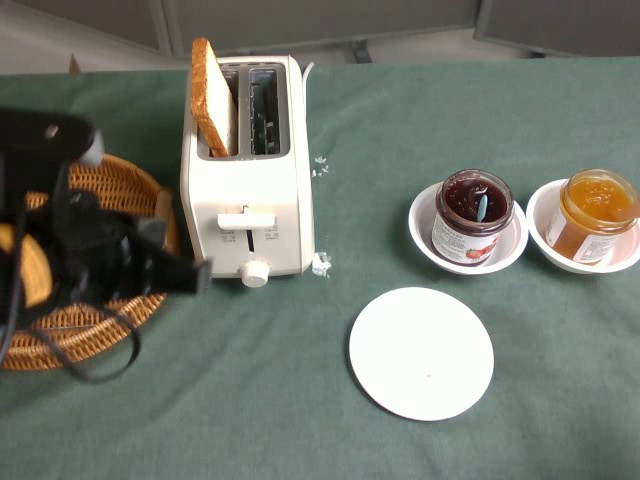}}
            {\includegraphics[width=\aspaoutcomeframewidth]{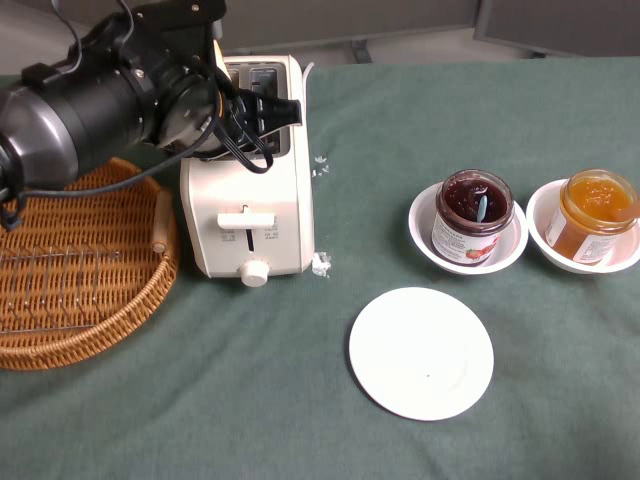}}
            {\includegraphics[width=\aspaoutcomeframewidth]{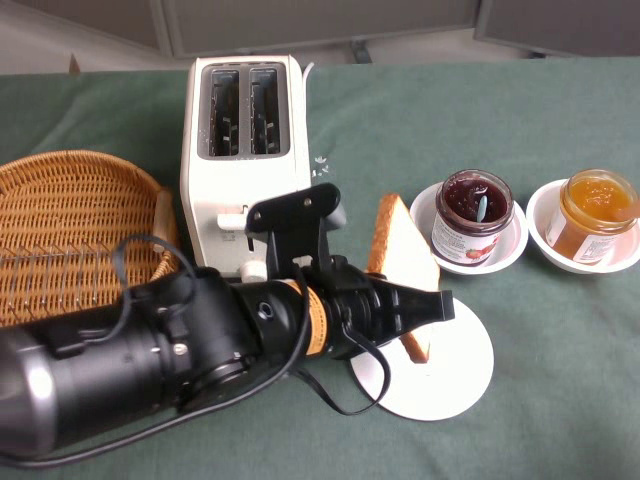}}
            {\includegraphics[width=\aspaoutcomeframewidth]{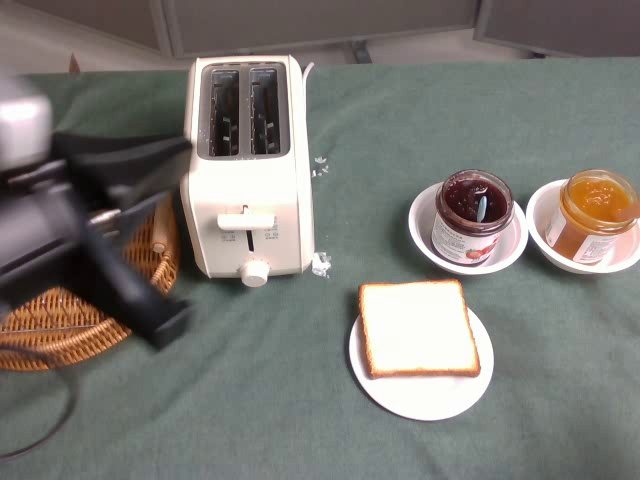}}
            {\includegraphics[width=\aspaoutcomeframewidth]{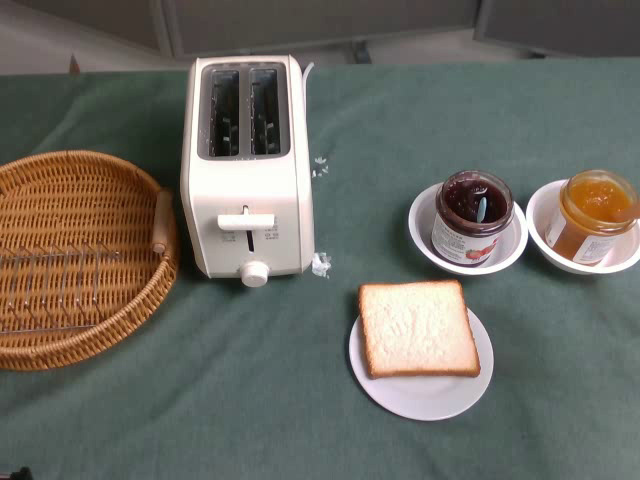}}
    \end{tabular}
    \caption{AsPa on the Piper robot. Each row shows one attempt from left to right. The towel ends up folded in the first row and bunched up in the second. In the third row, Piper spreads jam on the toast. In the fourth, the toast is still plain on the plate.}
    \label{fig:app_piper_rollout_cases}
\end{figure*}

\begin{figure*}[p]
    \centering
    \begin{tabular}{@{}lccccc@{}}
        \aspaoutcomerow{Toast insertion}{Success}
            {\includegraphics[width=\aspaoutcomeframewidth]{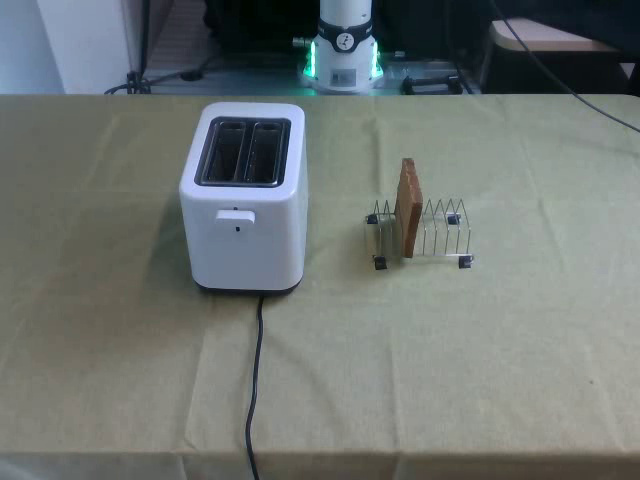}}
            {\includegraphics[width=\aspaoutcomeframewidth]{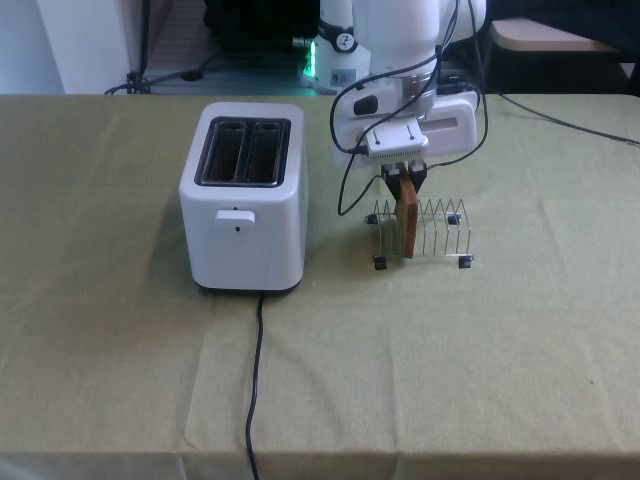}}
            {\includegraphics[width=\aspaoutcomeframewidth]{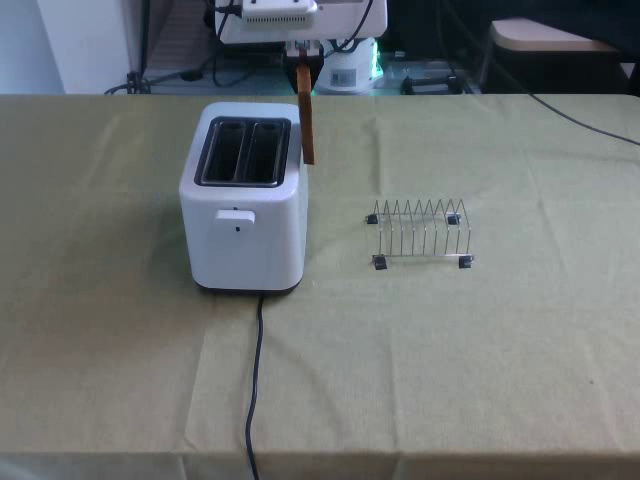}}
            {\includegraphics[width=\aspaoutcomeframewidth]{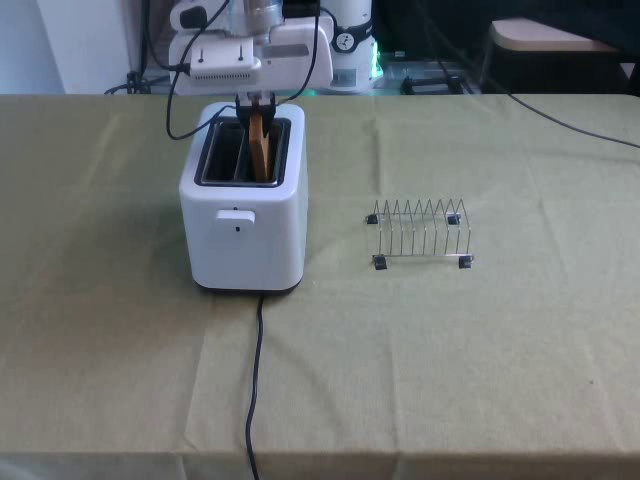}}
            {\includegraphics[width=\aspaoutcomeframewidth]{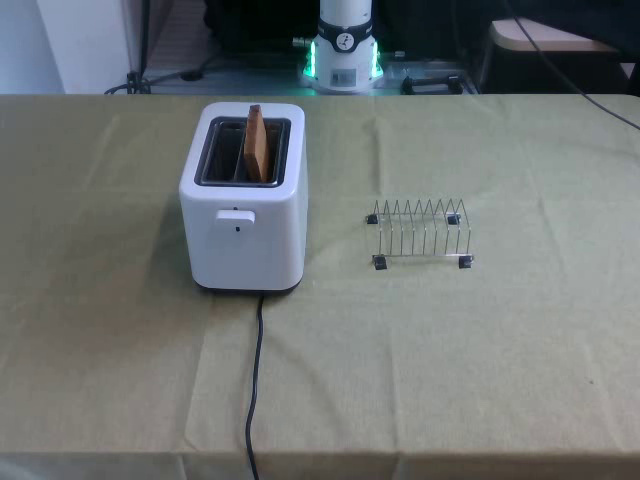}}
        \addlinespace[2pt]
        \aspaoutcomerow{Toast insertion}{Failure}
            {\includegraphics[width=\aspaoutcomeframewidth]{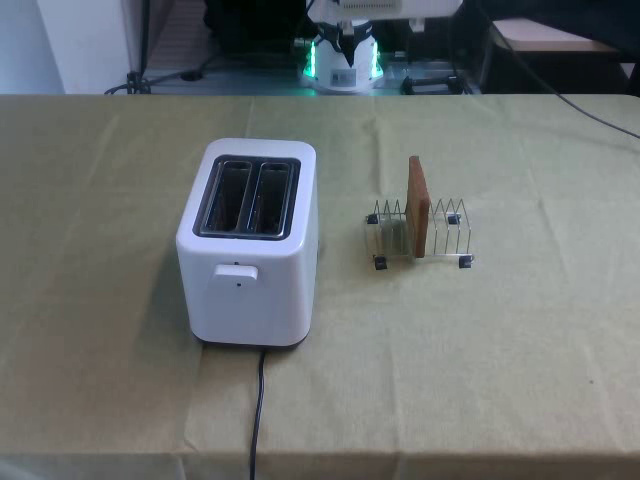}}
            {\includegraphics[width=\aspaoutcomeframewidth]{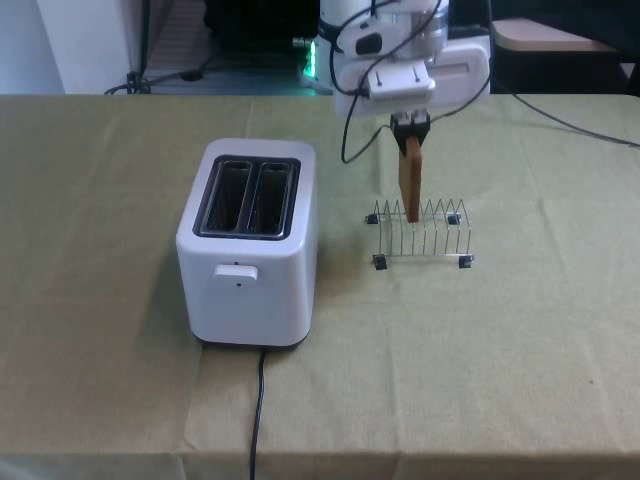}}
            {\includegraphics[width=\aspaoutcomeframewidth]{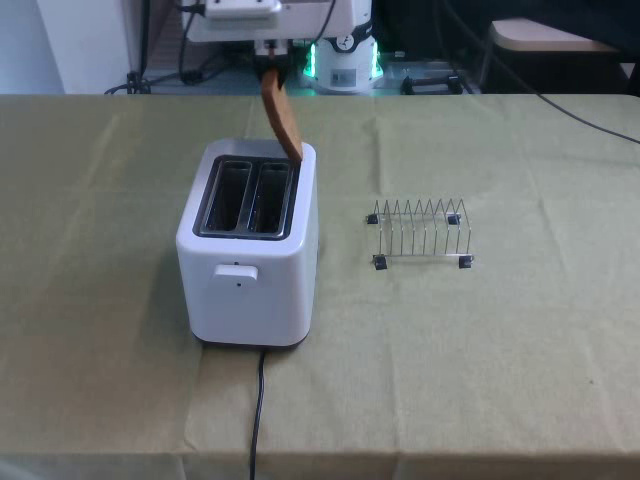}}
            {\includegraphics[width=\aspaoutcomeframewidth]{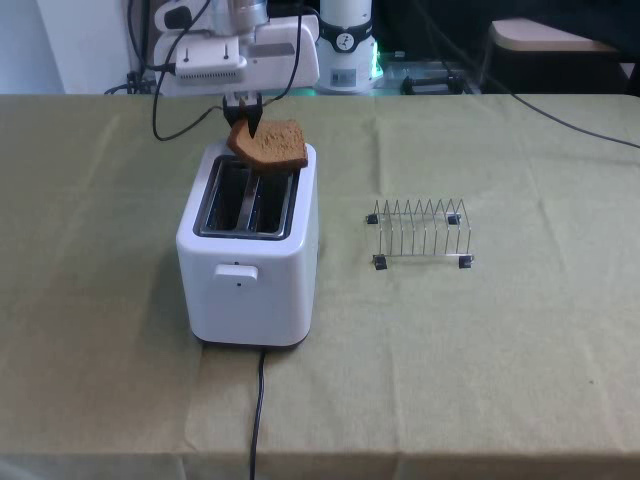}}
            {\includegraphics[width=\aspaoutcomeframewidth]{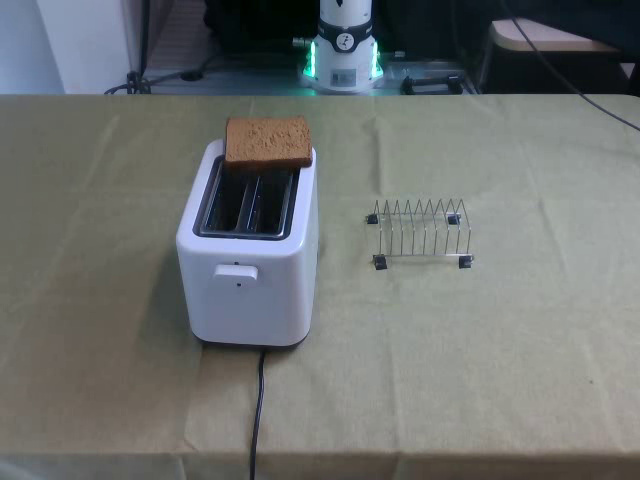}}
        \addlinespace[4pt]
        \aspaoutcomerow{Whiteboard wiping}{Success}
            {\includegraphics[width=\aspaoutcomeframewidth]{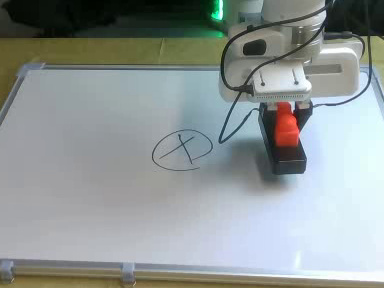}}
            {\includegraphics[width=\aspaoutcomeframewidth]{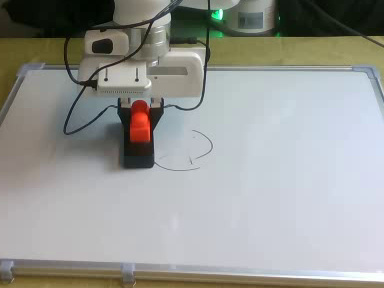}}
            {\includegraphics[width=\aspaoutcomeframewidth]{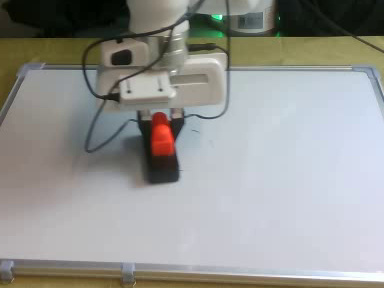}}
            {\includegraphics[width=\aspaoutcomeframewidth]{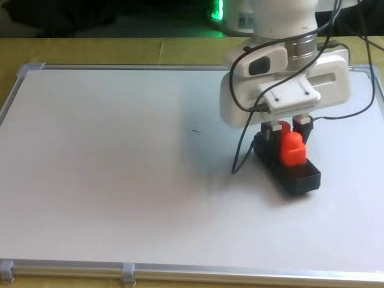}}
            {\includegraphics[width=\aspaoutcomeframewidth]{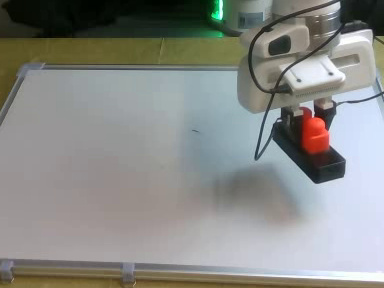}}
        \addlinespace[2pt]
        \aspaoutcomerow{Whiteboard wiping}{Failure (DreamZero)}
            {\includegraphics[width=\aspaoutcomeframewidth]{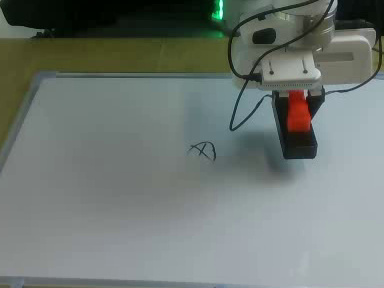}}
            {\includegraphics[width=\aspaoutcomeframewidth]{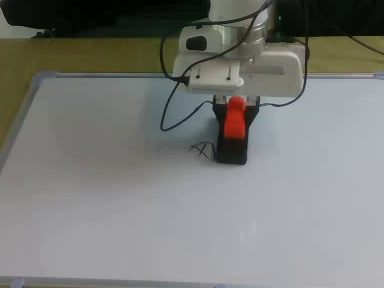}}
            {\includegraphics[width=\aspaoutcomeframewidth]{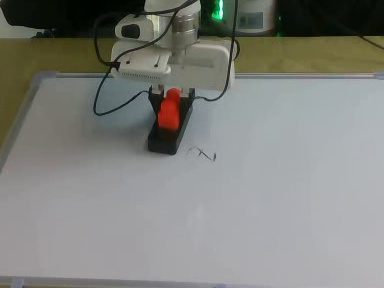}}
            {\includegraphics[width=\aspaoutcomeframewidth]{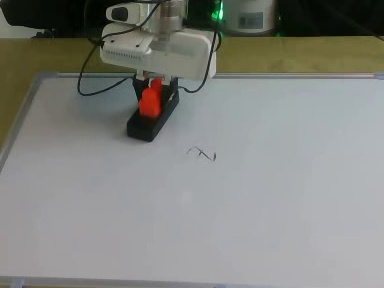}}
            {\includegraphics[width=\aspaoutcomeframewidth]{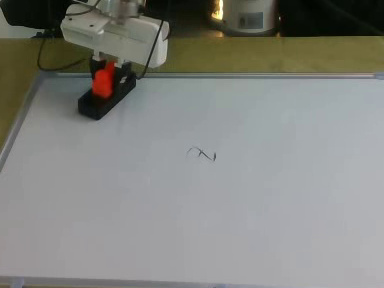}}
    \end{tabular}
    \caption{Toast and whiteboard tasks on the Franka robot. Each row shows one attempt from left to right. In the first row, AsPa puts the slice into the toaster. In the second, the slice ends up lying across the slot. AsPa wipes the board clean in the third row. DreamZero leaves a small mark in the fourth.}
    \label{fig:app_franka_rollout_cases}
\end{figure*}
\endgroup

\end{document}